\pdfoutput=1
\documentclass[10pt,logo,copyright]{nvidiatechreport}
\selectfont

\usepackage[authoryear,round]{natbib}
\usepackage{parskip}
\usepackage{setspace}
\usepackage[skins]{tcolorbox}
\usepackage{wrapfig}

\makeatletter
\renewcommand{\paragraph}{%
  \@startsection{paragraph}{4}{\z@}%
    {1\baselineskip \@plus .2\baselineskip}%
    {-0.4em}%
    {\normalfont\normalsize\bfseries}%
}
\makeatother

\newcommand{\dataengine}{VisualReasoningGym\xspace}
\newcommand{\ladderbenchmark}{VisualGym-Ladder\xspace}
\newcommand{\taskkind}[1]{\nolinkurl{#1}}

\definecolor{VGDarkBlue}{HTML}{264653}
\definecolor{VGTeal}{HTML}{2A9D8F}
\definecolor{VGYellow}{HTML}{E9C46A}
\definecolor{VGRed}{HTML}{E76F51}
\definecolor{VGGreen}{HTML}{76B900}

\newcommand{\tablebest}[1]{\cellcolor{VGTeal!20}\textbf{#1}}
\newcommand{\tablesecond}[1]{\cellcolor{VGYellow!25}#1}

\newtcolorbox{takeaway}[1][Takeaway]{
  enhanced,
  colback=nvidiagreen!6!white, colframe=nvidiagreen,
  boxrule=0.8pt, arc=2mm,
  boxsep=2pt, left=6pt, right=6pt, top=9pt, bottom=4pt,
  before skip=10pt, after skip=8pt,
  title={#1},
  fonttitle=\bfseries\small, coltitle=black,
  attach boxed title to top left={xshift=4mm, yshift=-\tcboxedtitleheight/2},
  boxed title style={colback=nvidiagreen, colframe=nvidiagreen,
    arc=1mm, boxrule=0pt, left=4pt, right=4pt, top=1.5pt, bottom=1.5pt},
}

\newtcolorbox{atomicexamplebox}{
  colback=VGTeal!5!white,
  colframe=VGTeal!30!white,
  boxrule=0.4pt,
  arc=1.5mm,
  boxsep=0.8mm,
  left=1.2mm,
  right=1.2mm,
  top=0.8mm,
  bottom=0.8mm,
  before skip=3pt,
  after skip=6pt,
  fontupper=\footnotesize\ttfamily\raggedright,
}

\newtcolorbox{atomicdatasetexamplebox}[1]{
  colback=VGTeal!5!white,
  colframe=VGTeal!30!white,
  boxrule=0.4pt,
  arc=1.5mm,
  boxsep=0.8mm,
  left=1.2mm,
  right=1.2mm,
  top=0.8mm,
  bottom=0.8mm,
  before skip=3pt,
  after skip=6pt,
  fontupper=\footnotesize\ttfamily\raggedright,
  before upper={
    \textcolor{VGDarkBlue}{
      \normalfont\footnotesize\bfseries #1
    }\par\smallskip
  },
}

\renewcommand{\titlefont}{%
  \color{nvidiagreen}\normalfont\bfseries\fontsize{15}{18}\selectfont
}
\newcommand{\papertitle}{VisualReasoningGym: Adaptive and Verifiable RLVR Datasets for Compositional Reasoning Across Scientific and Natural Images}
\title{\papertitle}
\author{%
  Ashkan Mirzaei\textsuperscript{1,*}\quad
  Ximing Lu\textsuperscript{2}\quad
  Muhammad Khalifa\textsuperscript{1}\quad
  Aviral Kumar\textsuperscript{1,3}\authorcr
  Karan Sapra\textsuperscript{1}\quad
  Atefeh Sohrabizadeh\textsuperscript{1}\quad
  Yejin Choi\textsuperscript{4}\quad
  Jan Kautz\textsuperscript{1}\quad
  David Acuna\textsuperscript{1,*}\\
  \textsuperscript{1}NVIDIA\quad
  \textsuperscript{2}University of Washington\quad
  \textsuperscript{3}Carnegie Mellon University\quad
  \textsuperscript{4}Stanford University\\
  \textbf{Project Website:}~\href{https://research.nvidia.com/labs/lpr/visualreasoninggym}{\texttt{research.nvidia.com/labs/lpr/visualreasoninggym}}%
}
\hypersetup{
  pdftitle={\papertitle},
  pdfauthor={Ashkan Mirzaei, Ximing Lu, Muhammad Khalifa, Aviral Kumar, Karan Sapra, Atefeh Sohrabizadeh, Yejin Choi, Jan Kautz, David Acuna}
}

\renewcommand{\absfont}{\mdseries\linespread{1.2}\fontsize{10}{12}\selectfont}
\begin{abstract}
\vspace{-6mm}
\textbf{Abstract:} We experimentally identify a limitation of static visual datasets for training multimodal reasoning models with RLVR: 
each image stays tied to a fixed question that provides learning signal only for some models, and only until they master it.
Yet the same images and their annotations can support questions that recover that signal and increase the complexity of the reasoning task. 
We argue that \textbf{visual datasets should be represented as a generative process} over images, annotations, and reasoning operations, with questions generated during training at the policy's learning frontier, and during evaluation at increasing difficulty until the model fails. We instantiate this vision in  \textbf{\dataengine{}}, a framework that repurposes existing datasets   into adaptive, verifiable RLVR datasets that connect perception to reasoning.
It
samples atomic visual tasks per image as individual questions and composes their answers using parametric reasoning programs, ranging from algebraic expressions and recurrences to  combinatorials.
The model must answer each visual question from the image and carry out the reasoning operation on its own answers to get the final answer.
Rollout feedback adjusts compositional difficulty dynamically.
We evaluate \dataengine{} as (1) a source of on-policy RL training data and (2) a benchmark to measure compositional proficiency.
During evaluation, even the best of 7 frontier models completes 8 difficulty levels of our benchmark on only 71.4\% of images.
During training, continuing RLVR from Qwen3-VL-8B raises held-out accuracy by \textbf{+17.9 points} and pass@5 compositional proficiency from 4.68 to \textbf{6.07 of 8 levels} (within the range of the frontier models evaluated zero-shot).
The gains transfer to 11/14 external benchmarks and to another model family, Nemotron-Omni (\textbf{+7.6} accuracy points).

\end{abstract}

\renewcommand{\copyrightext}{%
  \footerfont
  \textcopyright\, \the\year{} NVIDIA. All rights reserved.%
  \quad\textsuperscript{*} Equal contribution.%
}
\begin{document}
\maketitle
\abscontent

\par\noindent
\makebox[\linewidth][c]{%
    \begin{minipage}{\linewidth}
        \centering
        \vspace{2mm}
        \captionsetup{type=figure,justification=justified}%
        \includegraphics[width=1\linewidth]{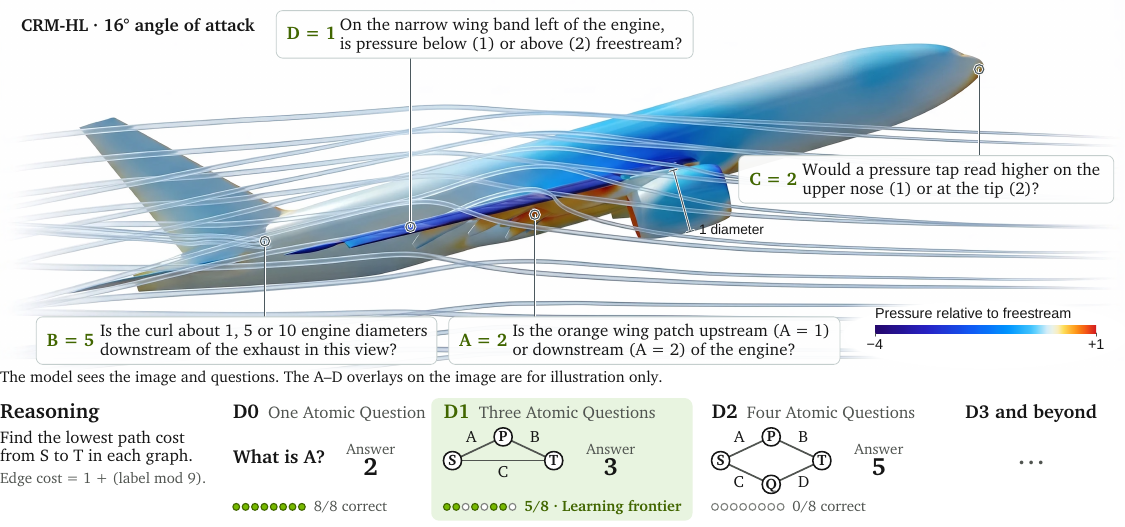}\par
        \setlength{\abovecaptionskip}{2pt}%
        \small
        \caption{\textbf{A visual datapoint represented as an adaptive generative process.} One image (here showing pressure and airflow around an aircraft) supports multiple perception questions (top, A to D). A reasoning program allows their answers to be composed into one verifiable problem (bottom). The model must answer each question from the image and carry out the reasoning on its own answers to get the final answer. Composing more questions allows harder problems from the same image. A static dataset fixes the question when it is built (D0). Here, the final problem is composed during training at the target policy's learning frontier (D1) and during evaluation at increasing difficulty until the model fails. \dataengine{} instantiates this vision.}
        \label{fig:scientific-teaser}
    \end{minipage}%
}\par

\section{Introduction}

The representation of visual reasoning datasets has remained structurally rigid, despite recent interest in how to collect, curate, and synthesize them for evaluation~\citep{charxiv,logicvista}, SFT~\citep{finevision,lgt}, RL~\citep{revisual-r1,vision-r1,vero}, and on-policy distillation~\citep{gkd,opsd}. Inherited from the supervised era of VQA~\citep{antol2015vqa}, a visual reasoning dataset is still often represented as   static triplets: (image, question, answer). This representation binds images and annotations to questions prescribed at dataset construction. Reinforcement learning with verifiable rewards (RLVR) challenges this. In group-relative methods such as GRPO~\citep{deepseekmath}, all-correct or all-incorrect rollout groups yield zero advantages.

In this work we return to first principles, questioning how  open  visual reasoning datasets should be represented for RLVR. 
As models proliferate and exhibit different capabilities, a fixed question's utility varies drastically across model families and can decline during training. Yet, the image and annotations behind it do not necessarily lose their learning value. We show that (i) the same static dataset yields mixed rollout groups for 68.4\% of questions under one 7B model but only 6.2\% under another of similar size; (ii) more than half of the questions selected for mixed outcomes at initialization become saturated within 150  steps; and (iii) when the original question produces only correct rollouts, 
simply generating new questions from the same image and metadata 
recovers a mixed-outcome question for 43.2\% of the image-annotation pairs. Thus, a fixed question can cease to have mixed-rollout outcomes even when the image and metadata behind it still support additional informative reasoning problems.

We  argue that visual reasoning datasets for RLVR should be represented as a generative process over the same images and annotations that static datasets already contain, with the question composed according to the current policy's capabilities. No image is re-rendered and no original question is discarded. Existing annotations are reused, enriched offline with extracted metadata when no available, and what changes is how the dataset and questions are represented. The image, its metadata, and a verifiable reasoning structure should define a space of possible questions, and the target's policy evolving capabilities determines which question to generate.
Existing solutions trade one requirement for another.  
Questions synthesized by a model~\citep{zhao2026absolute} may follow the policy but lack exact verification of the reasoning operation and, inside an RLVR  loop, invite reward hacking. Program-generated questions over existing annotations~\citep{hudson2018gqa} are verifiable, but generated once and frozen into static triplets with no policy in the loop. Rendered or procedurally generated images~\citep{johnson2017clevr} are verifiable and could be made adaptive, but require rendering~\citep{metasim} rather than reusing real  images and annotations that datasets already contain.

We instantiate this abstraction in \textbf{\dataengine{}} (Figure~\ref{fig:scientific-teaser}), a framework that repurposes existing scientific and natural images and their annotations into adaptive, verifiable RLVR datasets that connect perception to reasoning. \dataengine{} samples grounded atomic visual questions and composes their answers using executable reasoning programs such that difficulty is set by the number of composed questions and the targeted reasoning operation is computed rather than annotated. Rollout feedback advances each environment's difficulty as the policy masters the current level.

We evaluate \dataengine{} as (1) a source of on-policy RL training data and (2) a benchmark, \ladderbenchmark{}, for measuring compositional proficiency: the mean number of consecutive difficulty levels passed by a model. During evaluation, even the best of 7 frontier models completes 8 difficulty levels on only 71.4\% of images, and the ladder can be extended as models advance. During training, continuing RLVR from Qwen3-VL-8B raises held-out pass@5 compositional proficiency from 4.68 to 6.07 of 8 levels, within the range of the frontier models evaluated zero-shot, and accuracy by 17.9 points. The gain comes from connecting perception to reasoning: with the same recipe, training on the atomic visual questions alone or on text-only reasoning environments gains less than 4 points. The gains transfer to 11 of 14 external benchmarks, hold on top of a distilled initialization (13 of 14), and extend to Nemotron-Omni.

\begin{figure}[!t]
    \centering
    \includegraphics[width=\linewidth]{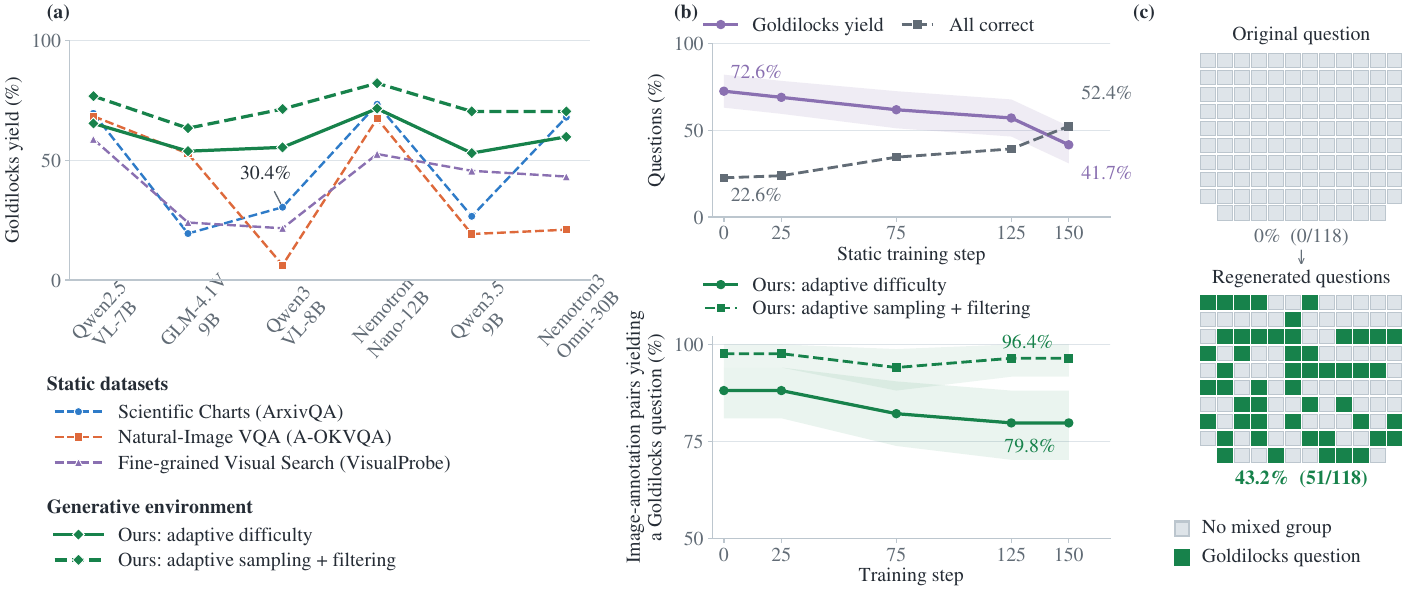}
    \vspace{-7mm}
    \captionsetup{type=figure,justification=justified}%
    \caption{\textbf{The limits of static visual reasoning data for RLVR.}
    Goldilocks yield is the percentage of questions producing both
    correct and incorrect responses among $K{=}8$ rollouts.
    (Higher is better)
    \textbf{(a) Static problems are informative only for some models.} We evaluate 500 fixed questions per
    static dataset across  six models from three families, \dataengine{} simulations use 47
    question templates. The solid green simulates a sampler that uses  rollout feedback to choose difficulty
     for each environment, then sample problems at those levels. 
     Adaptive sampling + filter  simulates a sampler that additionally generates a larger candidate buffer and retain the groups with mixed outcomes.
      Both use identical per-environment allocations and a 500-problem denominator.
    \textbf{(b)  Static problems can lose learning value during training.}
    (Top) We track 84 fixed   training questions for Qwen3-VL-8B-Thinking. 
    Questions were  selected at the beginning for mixed outcomes in an independent calibration.
    Purple shows yield; gray shows all-correct groups.
    (Bottom) \dataengine{} simulations apply the two sampling strategies from (a) to the same 84 image-annotation pairs at the same
    checkpoints.
     \textbf{(c) Fixed problems leave images and annotations underused.} Keeping the policy, image, 
    and annotations fixed, question regeneration yields at least one Goldilocks question 
    for 51 of 118 images.
    Visual RLVR datasets should be represented as a process over reusable images, annotations, and reasoning operations, generating questions
    according to the model family and the target policy learning frontier.
    }
    \label{fig:static-limits}
\end{figure}
\section{The Limits of Static Visual Reasoning Data for RLVR  }
\label{sec:premethod}

With binary correctness rewards, all-correct and all-incorrect response
groups have zero GRPO task-reward advantages. Following the mixed-outcome
criterion used by DAPO~\citep{dapo}, we measure \emph{Goldilocks yield}. This is
the fraction of questions producing both correct and incorrect responses. Formally,  for a question $q \in D$, let $c_K(q,\pi)$ count the correct responses among
$K$ rollouts from policy $\pi$ we define:
\begin{equation}
    \widehat{Y}_K(D,\pi)
    = \frac{1}{|D|}\sum_{q\in D}
      \mathbf{1}\!\left[0<c_K(q,\pi)<K\right].
    \label{eq:goldilocks-yield}
\end{equation}
We use $K{=}8$ and report yield as a percentage. This is a property of a question set and a policy together, so we use it as a proxy to study (1) how much learning signal the same static questions provide across models and over training, and (2) whether recomposing questions is able to restore the 
image-annotation pairs.

\textbf{Static Questions Are Informative Only for Some Models.}
We estimate goldilocks yield under $K{=}8$ rollouts for 500 randomly
sampled items from each of 3 training sets: scientific figures
(ArxivQA~\citep{arxivqa}), natural-image VQA (A-OKVQA~\cite{okvqa}), and fine-grained visual search
(VisualProbe-train~\citep{visualprobe}). Evaluations cover 6 open-weight vision-language models
across three model families.
Figure~\ref{fig:static-limits}(a) shows that A-OKVQA yields
$68.4\%$ for Qwen2.5-VL-7B-Instruct but only $6.2\%$ for
Qwen3-VL-8B-Instruct. Even choosing the best of the 3 datasets for
each model leaves Qwen3-VL-8B-Instruct at $30.4\%$.

\textbf{Static Questions Can Lose Learning Value During Training.}
To test whether learning value declines within a run, we evaluate Qwen3-VL-8B-Thinking checkpoints on 84 fixed questions from its training set.
These questions were selected for mixed outcomes in an independent initialization calibration. Every plotted checkpoint uses fresh $K{=}8$
rollouts. Over 150 training steps, Goldilocks yield falls from $72.6\%$ to
$41.7\%$, while all-correct groups rise from $22.6\%$ to $52.4\%$
(Figure~\ref{fig:static-limits}(b)).

\textbf{Fixed Questions Leave Images and Annotations Underused.} A fixed question can lose learning signal while its image and annotations still support informative questions. To study this, we select 118 images whose original questions receive all-correct responses from Qwen3-VL-8B-Instruct in three independent groups of 8 rollouts . This is a finite-sample criterion, so a fresh group of 8 could still be mixed for some of these questions. Holding the policy, decoding strategy, images, and GT annotations fixed, question regeneration yields at least one Goldilocks question for 51 of these images ($43.2\%$; Figure~\ref{fig:static-limits}(c)).
The same effect appears during training: at the checkpoints of Figure~\ref{fig:static-limits}(b), regenerating questions recovers mixed groups (Figure~\ref{fig:static-limits}(b), bottom).

\begin{takeaway}[Takeaway]
\begin{itemize}[leftmargin=*, nosep]
 \item The usefulness of a visual RLVR dataset is determined by both the questions and the policy. A static dataset binds images and annotations to a predefined collection of questions, whose learning value varies across policies and during training.
  \item Static visual questions can cease to provide learning signal even when the underlying images and metadata still support informative reasoning problems.
  \item A visual reasoning dataset for RLVR is therefore more effectively represented as an adaptive generative process over each image, its metadata, and a verifiable reasoning structure, allowing problems to be generated for multiple model families and at the current policy's learning frontier.
\end{itemize}
\end{takeaway}

\section{\dataengine: Adaptive and Verifiable Reasoning Datasets}
\label{sec:method}

 \textbf{Visual Datasets as a Generative Process.} A visual reasoning dataset is conventionally a set of static triplets $\mathcal{D}={(I_j,q_j,y_j)}$, a representation inherited from supervised VQA. Each image is bound to the questions written at construction time. We instead represent a dataset as a collection of generators, one per image. Given an image $I$, annotations and metadata $M$, a family of verifiable reasoning operations $\mathcal{F}$, and a difficulty level $d$, a generator returns a question $q$ and its label $y$,
 \begin{equation}
 \vspace{-1mm}
 (q, y) \sim G(I, M, \mathcal{F}, d). \label{eq:generative-dataset}
 \vspace{-1mm}
 \end{equation}

 \textbf{Compositional Visual Reasoning.} We use the term for problems whose answer requires solving several grounded visual sub-questions on a single image and combining their answers through a reasoning operation to get to the final answer (Figure~\ref{fig:visual-gym-overview} bottom).
 The sub-questions may be independent given the image. The composition lies in the reasoning operation over their answers, which the model must carry out without access to the intermediate values. Concretely, in our notation, $q$ requires solving $n(d)$ sub-questions  and applying an operation from $\mathcal{F}$ to their answers. Atomic questions capture visual relations, and the reasoning program combines their integer answers with an operator. This follows earlier compositional VQA datasets~\citep{johnson2017clevr,hudson2018gqa,chartqa,cogs}, but with more sub-questions and operators. Composition size $n(d)$ sets the number of atomic inputs rather than guaranteeing deeper reasoning at each step. The image and annotations are those of the static dataset, enriched once offline with extracted metadata (Section~\ref{sec:perceptual-annotation}). Unlike the static representation, a question is sampled rather than stored and the target is computed.
 Static triplets are still recovered as the special case $d{=}0$ with the original question, so no existing question is discarded. The difficulty $d$ is the interface to the policy. During training it is advanced from rollout feedback (\ref{sec:adaptive-training}). During evaluation it is increased until the model fails (\ref{sec:ladder}). We refer to $G$ with its difficulty as an \emph{environment} but emphasize
 questions are single-turn. 

 \subsection{From Static Triplets to Adaptive Datasets}

\begin{figure}[t]
    \centering
    \includegraphics[width=\linewidth]{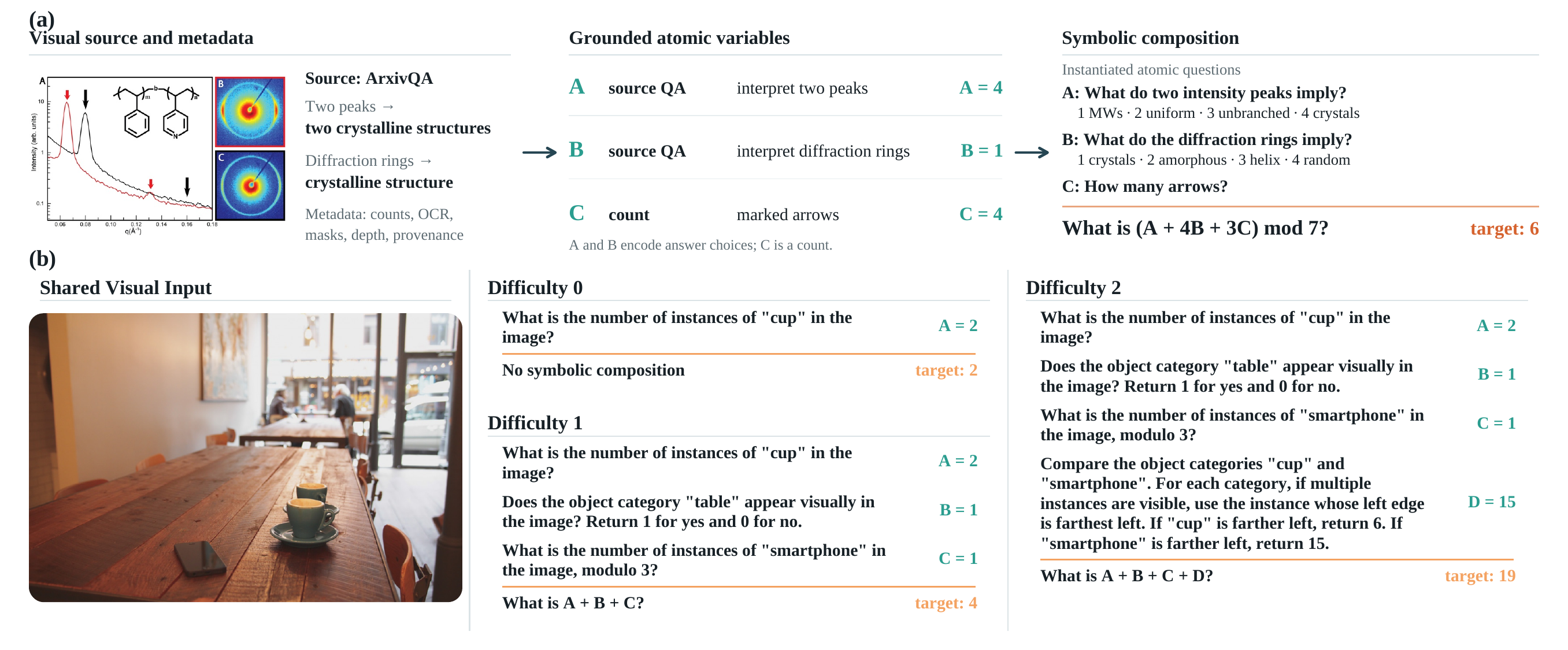}
    \vspace{-6mm}
    \captionsetup{type=figure,justification=justified}%
    \caption{\textbf{\dataengine{} turns a static image-annotation pair into a RLVR environment.}
    \textbf{(a)} The offline stage extracts metadata $M$ from the image and its source labels once. The online stage samples atomic visual questions from $M$, each with an integer answer, and composes the answers with an executable program that computes the target. The model sees the image, the atomic questions, and the final instruction, not the intermediate answers.
    \textbf{(b)} On a fixed image, the difficulty $d$ sets the number of composed questions $n(d)$: D0 recovers the original question, and each higher level adds atomic questions to the same program family. During training, images and program families are resampled at every level.
    }
    \label{fig:visual-gym-overview}
    \vspace{-6pt}
\end{figure}
Given a static dataset, \dataengine{} builds one RLVR environment per image in two stages, offline perceptual annotation (when necessary) and online task generation with the metadata $M$ acting as the interface between perception and reasoning (Figure~\ref{fig:visual-gym-overview}).
\label{sec:visual-sources-supervision}
Our instantiation of \dataengine{} uses 9 source datasets spanning natural scenes, counting benchmarks, scientific figures, infographics, and visual question answering (Appendix~\ref{sec:source-dataset-composition}). The framework is not tied to these sources. The offline stage requires only images, and source annotations, when present, are normalized into atomic tasks. 
Source questions with integer answers retain their original values. All other questions are converted.
When conversion happens, we further run an independent VLM to 
ensure
correctness
across 5 trials. We keep the question if at least one trial is correct.

Formally, 
question generation implements $G$ in Equation~\ref{eq:generative-dataset} in two steps. First, for each of $n(d)$ positions it samples an atomic task family $k_i$  and calls its generator $g_{k_i}$, which returns a question $q_i$ with an integer answer $a_i$. Second, a symbolic program $f_\phi \in \mathcal{F}$ computes the final target (see Appendix~\ref{sec:final-task-catalog} for examples):
\begin{equation}
    (q_i, a_i) = g_{k_i}(I, M; \xi_i), \quad a_i \in \mathbb{Z}, \qquad y = f_{\phi}(a_1, \ldots, a_{n(d)}).
    \label{eq:visual-gym-composition}
\end{equation}
Here, $\xi_i$ denotes sampling choices such as the object class (e.g., \taskkind{instance_count}: count that class), and $\phi$ specifies the program family and its parameters. The composed question $q$ consists of the image, the atomic questions $q_1,\ldots,q_{n(d)}$, and the final instruction.

\textbf{Perceptual Annotation Pipeline.}
\label{sec:perceptual-annotation}
To populate $M$, a VLM identifies countable object classes, their instance counts, and readable words. Each predicted class is then passed to SAM~3 as an open-vocabulary prompt. We retain a class only when its predicted count matches the number of non-empty masks returned by SAM~3, discarding any mismatches.
For each retained instance, we store its segmentation mask, bounding box, pixel area, and confidence score. Depth Anything~3 provides relative depth maps for natural scenes with meaningful 3D structure. We skip depth estimation for flat media such as charts and documents. The metadata also includes the readable words and the dominant image color. Figure~\ref{fig:visual-gym-overview} shows how these annotations support count, depth, and referential atomic tasks. See the supplement for annotation settings.

\textbf{Atomic Visual Tasks.}
\label{sec:atomic-visual-tasks}
Each atomic task extracts a single integer from an image. We implement 34 task families in four groups: existence and counting (presence, object counts, thresholded queries), spatial attributes (area comparison, relative depth, bounding-box overlap, position), semantic properties (text recognition, dominant and instance color), and referential reasoning (questions about objects marked by boxes, outlines, or arrows). The algorithm is not limited to those. The set is extensible. Future versions can expand on this.
Task builders verify that the required annotations are available: depth tasks require depth maps, and area tasks require masks. Marker-based tasks may add a box, outline, or arrow to identify an object, but each composite problem contains at most one task that modifies the image. Questions are generated directly from the image and stored metadata without querying an online vision model.

\begin{wrapfigure}{r}{0.40\textwidth}
    \centering
    \vspace{-4mm}
    \includegraphics[width=\linewidth]{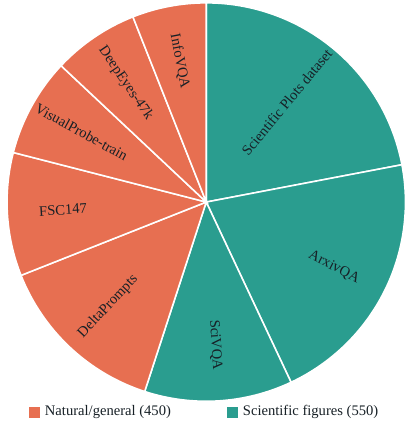}
    \vspace{-8mm}
    \caption{\textbf{Source composition of \ladderbenchmark{}-Full.} The 1,000 images are reused across all 8 difficulty levels.}
    \vspace{-6mm}
    \label{fig:benchmark-composition}
\end{wrapfigure}

\textbf{Symbolic Composition.}
\label{sec:symbolic-composition}
The symbolic program takes the ordered atomic integers $\mathbf{a} = [a_1, \ldots, a_n]$, generates a final natural-language prompt, and computes the ground-truth target $y = f_\phi(\mathbf{a})$. We implement 26 program families covering arithmetic, modular operations, linear comparisons, sorting, recurrences, graph queries, and constrained selection.
Twenty-one families return integers, and five return real values. Each integer family can be instantiated either as a direct-answer query or as a multiple-choice question with 
four to six local distractors within the program's feasible output range.
Real-valued families are evaluated through direct numeric answers. 
We emphasize this set is not restricted, and future versions can expand on this.

\textbf{Difficulty and Dataset Construction.}
\label{sec:difficulty-construction}
The difficulty parameter $d$ sets the number of atomic questions $n(d)$. At $d=0$, the task contains one atomic question without symbolic composition. At higher levels, the model must solve and combine $d+2$ atomic questions.
Training and evaluation use disjoint sets of images. Within each split and difficulty level, we sample the 9 source datasets with roughly equal frequency. Within each source, we balance the atomic tasks and images used for creating the samples. 
Across difficulty levels, we fix the symbolic program family for each position in a split. The levels are therefore aligned by symbolic computation. Figure~\ref{fig:visual-gym-overview} reuses a single image to illustrate how the number of atomic variables increases with $d$.

\subsection{Training and Evaluating for Compositional Reasoning}

\subsubsection{\ladderbenchmark{}: a Compositional Proficiency Benchmark}
\label{sec:ladder}

\textbf{Construction.}
\ladderbenchmark{}-Full contains 1,000 image environments: 550 scientific figures and 450 natural or general images (Figure~\ref{fig:benchmark-composition}). The 100-image \ladderbenchmark{}-MINI subset is included within Full with the same source proportions. Each environment fixes an image and program family, instantiating levels $d=0,\ldots,7$ as nested prefixes of one reasoning chain (Figure~\ref{fig:output-examples}). Level D0 uses the first atomic question in this chain, which need not match the original source question. Levels D1 through D7 compose three to nine atomic questions. In total, \textbf{Full contains 8,000 questions} and MINI contains 800. Each question is evaluated independently with $K$ sampled responses. Tables in the main paper evaluate on \ladderbenchmark{}-Full. Appendices~\ref{sec:mini-results} and~\ref{sec:additional-analyses} use \ladderbenchmark{}-MINI for compact comparisons and fine-grained diagnostics.

\textbf{Metrics.}
Let $c_{ids}\in\{0,1\}$ be the correctness of response $s$ at level $d$ of
environment $i$, with $N{=}1{,}000$ environments, $L{=}8$ levels, and $K{=}5$
responses. \emph{Accuracy} averages correctness over all responses,
$A=\tfrac{100}{NLK}\sum_{i,d,s}c_{ids}$. For a subset $S$ of $k$ response
indices, a level is passed if any response in $S$ is correct, and $h_i(S)$ is
the number of consecutive levels passed from D0. \emph{Proficiency} at pass@$k$
is $P_k=\tfrac{1}{N}\sum_i\mathbb{E}_S[h_i(S)]$, ranging from $0$ to $L$, and
\emph{all levels passed} is $C_k=\tfrac{100}{N}\sum_i\mathbb{E}_S[\mathbf{1}\{h_i(S)=L\}]$.
Both expectations average over all $\binom{K}{k}$ subsets, using the same
response indices at every level.

\textbf{Compositional Proficiency vs Accuracy.}
The first failed level locates the depth at which a model breaks, whereas accuracy averages over levels that ask for different amounts of composition. 
Proficiency therefore measures compositional reasoning as defined in Section~\ref{sec:method}: 
the deepest composition on one image whose final answer a model still reaches. Under a fixed decoding budget, proficiency stops at the first failed level. It therefore depends on visual perception, symbolic computation, and completing within the token limit. Appendix~\ref{sec:additional-analyses} reports per-level accuracy, output-budget sensitivity, human label audits, and intermediate atomic-answer checks on \ladderbenchmark{}-MINI.

\textbf{Difficulty.}
The difficulty comes from the representation rather than from new images or
annotations: the same environments that pose a single atomic question at D0
support compositions that the strongest available systems fail. In \autoref{tab:in-task-main-8k} we show frontier
models complete the full ladder for at most 71.4\% of environments and reach a
pass@5 proficiency of 6.44 of 8 levels, while open 8B models complete 40.5\% and
reach 4.68. The spread between the two groups
shows that the tasks are solvable and discriminative, and the headroom above
the best frontier model shows that the ladder is not saturated.

\subsubsection{Policy-Adaptive Training}
\label{sec:adaptive-training}

\textbf{Hand-designed schedule.} This is the simplest setting our data enables. Static datasets do not support this. Training follows a fixed sequence of difficulty levels starting at D0, for N epochs each, carrying the model checkpoint forward between stages. Difficulty advances globally based on human-heuristics. This setting is laborious and may require tuning if the model changes.

 \textbf{Adaptive difficulty.}
  Each environment maintains a window of up to
  three unlocked difficulty levels, initially
  containing only D0.
  We sample an environment uniformly, then a
  difficulty uniformly from its window, and draw a
  question at that level.
  To decide when to increase difficulty, we track the fraction of correct responses at each environment’s highest unlocked level, accumulating results across training steps.
  Once accuracy reaches at least 70\% over at
  least 16 rollouts, we unlock the next available
  level, reset the statistics, and retain up to
  three highest unlocked levels in the window.
  Difficulty adaptation therefore reuses the
  training rollouts without additional inference.

  \textbf{Adaptive difficulty + oversampling
  and filtering.}
  \dataengine{} changes the data rather than the algorithm, so algorithmic filters such as DAPO's dynamic sampling~\citep{dapo} are complementary to it.
  The same curriculum can be extended by
  oversampling candidate questions at the selected
  difficulty levels.
  For each candidate, we collect a rollout
  group and retain the complete group only if it
  contains both correct and incorrect answers.
  A temporary buffer accumulates retained groups
  until the training batch is full, reusing their
  rollouts for the current policy update.
  All candidate outcomes, including discarded
  groups, contribute to the curriculum statistics
  under the same graduation rule, avoiding
  selection bias in difficulty advancement.
  This concentrates policy updates on Goldilocks
  questions at the cost of additional rollout
  generation.

\section{Experiments}
\label{sec:experiments}
\begin{table*}[t]
    \centering
    \begin{minipage}[t]{0.60\textwidth}
        \vspace{-10pt}
        \caption{\textbf{In-domain compositional reasoning on \ladderbenchmark{}-Full.} The benchmark contains 8,000 questions across eight difficulty levels (D0--D7) from 1,000 image environments. Accuracy is averaged over five sampled responses per question; parentheses report the sample standard deviation across five response-index runs. Under pass@$k$, a level is passed if any of the $k$ responses is correct. Proficiency counts consecutive levels passed starting from D0. All levels passed is the percentage of images that pass every level. Both pass@$k$ metrics average over all $k$-of-five response subsets, using the same subset across levels. Frontier models are evaluated zero-shot. Output lengths are limited to 8,192 tokens for Qwen and frontier models. Table~\ref{tab:in-task-mini} reports results on the 100-image MINI subset.}
        \vspace{8pt}
        \label{tab:in-task-main-8k}
        \centering
        \tiny
        \setlength{\tabcolsep}{3pt}
        \renewcommand{\arraystretch}{1.08}
        \resizebox{\linewidth}{!}{%
        \begin{tabular}{@{}lccccc@{}}
        \toprule
        Model & Accuracy & \multicolumn{2}{c}{Proficiency}
        & \multicolumn{2}{c}{All levels passed (\%)} \\
        \cmidrule(lr){3-4}\cmidrule(lr){5-6}
        & (\%) & pass@3 & pass@5 & pass@3 & pass@5 \\
        \midrule
        GPT-6 Astra & 85.09 (0.11) & 6.35 & 6.43 & 69.9 & 71.4 \\
        Gemini 3.8 Flash & 83.35 (0.04) & 6.30 & 6.40 & 68.6 & 70.3 \\
        GPT-5.6 Sol & 83.52 (0.08) & 6.28 & 6.44 & 68.2 & 71.0 \\
        Kimi K3 & 81.94 (0.09) & 6.17 & 6.32 & 66.3 & 68.7 \\
        Claude Opus 5 & 82.66 (0.16) & 6.09 & 6.22 & 66.1 & 68.4 \\
        Claude Opus 4.8 & 75.23 (0.28) & 5.63 & 5.88 & 56.8 & 61.2 \\
        Grok 4.6 & 78.94 (0.12) & 5.77 & 5.96 & 61.1 & 64.6 \\
        \midrule
        Qwen3-VL-8B-Thinking (Base) & 53.11 (0.20) & 4.18 & 4.68 & 32.2 & 40.5 \\
        \midrule
        + RLVE (text-only RL) & 57.05 (0.33) & 4.42 & 4.93 & 35.3 & 43.3 \\
        + Direct Source-Task RLVR & 56.82 (0.36) & 4.43 & 4.87 & 35.2 & 42.4 \\
        + Base Questions - D0 only & 55.98 (0.40) & 4.43 & 4.94 & 35.7 & 43.5 \\
        \midrule
        \textbf{+ Ours (hand-designed schedule)} & 65.25 (0.25) & 5.09 & 5.55 & 45.0 & 53.4 \\
        \textbf{+ Ours (adaptive schedule)} & \textbf{70.97 (0.35)} & \textbf{5.61} & \textbf{6.07} & \textbf{53.8} & \textbf{62.1} \\
        \midrule
        DeltaPrompt & 56.84 (0.15) & 4.39 & 4.85 & 35.4 & 42.8 \\
        \textbf{+ Ours (adaptive schedule)} & \textbf{73.26 (0.32)} & \textbf{5.76} & \textbf{6.17} & \textbf{56.3} & \textbf{64.7} \\
        \bottomrule
        \end{tabular}%
        }
    \end{minipage}\hfill
    \begin{minipage}[t]{0.38\textwidth}
        \vspace{-10pt}
        \centering
        \captionsetup{type=figure}
        \caption{\textbf{Adaptive curriculum progression and held-out performance} for Qwen3-VL-8B-Thinking initialized from DeltaPrompt.
        \textbf{(a)} Environment distribution across highest unlocked difficulty levels over training steps.
        \textbf{(b)} Validation accuracy on fixed D7 tasks (macro-averaged over task forms with greedy decoding) and average external benchmark score across 9 of the tasks in Table~\ref{tab:qwen3-main-results}.}
        \vspace{2pt}
        \label{fig:visualgym-training-dynamics}
        \includegraphics[width=\linewidth]{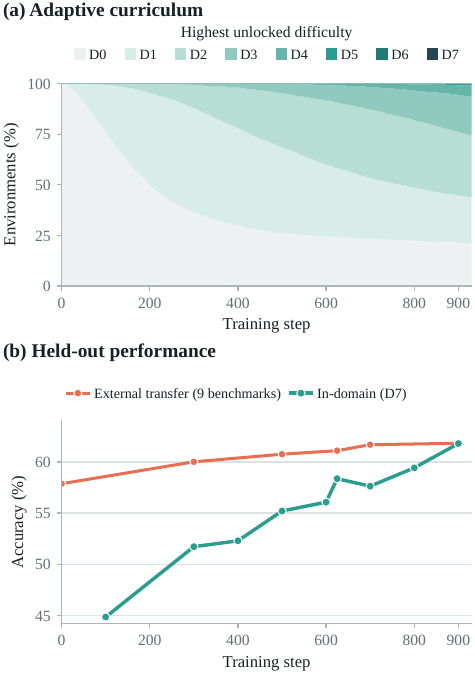}
    \end{minipage}
\end{table*}

\begin{table*}[t]
\vspace{-2mm}
    \centering
    \caption{\textbf{External transfer.} Values are mean accuracy (\%). VisualProbe averages its Easy, Medium, and Hard splits. The final column reports the average across all 14 benchmark settings shown in appendix. We do not optimize for those tasks, yet performance increases in most wrt to its respective base model. Decoding settings are fixed and matched. More results  and standard errors in ~\ref{sec:additional-external-results}. 
    }
    \label{tab:qwen3-main-results}
    \tiny
    \renewcommand{\arraystretch}{1.15}
    \setlength{\aboverulesep}{0pt}
    \setlength{\belowrulesep}{0pt}
    \setlength{\tabcolsep}{3pt}
    \begin{tabularx}{\textwidth}{@{}l*{6}{>{\centering\arraybackslash}X}cc@{}}
        \toprule
        & \multicolumn{3}{c}{Fine-grained visual search}
        & \multicolumn{2}{c}{Scientific figures/charts}
        & \multicolumn{2}{c}{Compositional reasoning} & \\
        \cmidrule(lr){2-4}\cmidrule(lr){5-6}\cmidrule(lr){7-8}
        Method
        & $V^\star$Bench
        & \shortstack{VisualProbe\\(E/M/H avg.)}
        & HRBench4K
        & CharXiv
        & ChartQAPro
        & BabyVision
        & ZEROBench-Sub
        & \shortstack{Average\\(14 benchmarks)} \\
        \midrule
        Base
        & \mbox{\makebox[3em][r]{78.64}\,\phantom{(+4.82)}}
        & \mbox{\makebox[3em][r]{32.81}\,\phantom{(+8.62)}}
        & \mbox{\makebox[3em][r]{72.40}\,\phantom{(+3.43)}}
        & \mbox{\makebox[3em][r]{53.40}\,\phantom{(+3.24)}}
        & \mbox{\makebox[3em][r]{56.97}\,\phantom{(+2.23)}}
        & \mbox{\makebox[3em][r]{10.82}\,\phantom{(+4.82)}}
        & \mbox{\makebox[3em][r]{19.52}\,\phantom{(+1.20)}}
        & \mbox{\makebox[3em][r]{52.69}\,\phantom{(+3.65)}} \\
        +   \dataengine{}
        & \mbox{\makebox[3em][r]{\textbf{83.46}}\,\textcolor{VGGreen}{(+4.82)}}
        & \mbox{\makebox[3em][r]{\textbf{41.43}}\,\textcolor{VGGreen}{(+8.62)}}
        & \mbox{\makebox[3em][r]{\textbf{75.83}}\,\textcolor{VGGreen}{(+3.43)}}
        & \mbox{\makebox[3em][r]{\textbf{56.64}}\,\textcolor{VGGreen}{(+3.24)}}
        & \mbox{\makebox[3em][r]{\textbf{59.20}}\,\textcolor{VGGreen}{(+2.23)}}
        & \mbox{\makebox[3em][r]{\textbf{15.64}}\,\textcolor{VGGreen}{(+4.82)}}
        & \mbox{\makebox[3em][r]{\textbf{20.72}}\,\textcolor{VGGreen}{(+1.20)}}
        & \mbox{\makebox[3em][r]{\textbf{56.34}}\,\textcolor{VGGreen}{(+3.65)}} \\
        \midrule
        DeltaPrompt
        & \mbox{\makebox[3em][r]{81.57}\,\phantom{(+1.78)}}
        & \mbox{\makebox[3em][r]{34.07}\,\phantom{(+9.27)}}
        & \mbox{\makebox[3em][r]{{77.62}}\,\phantom{(+0.56)}}
        & \mbox{\makebox[3em][r]{55.40}\,\phantom{(+2.30)}}
        & \mbox{\makebox[3em][r]{{59.81}}\,\phantom{(+0.71)}}
        & \mbox{\makebox[3em][r]{13.32}\,\phantom{(+2.47)}}
        & \mbox{\makebox[3em][r]{\textbf{20.90}}\,\phantom{(-0.24)}}
        & \mbox{\makebox[3em][r]{54.76}\,\phantom{(+2.71)}} \\
        +  \dataengine{}
        & \mbox{\makebox[3em][r]{\textbf{83.35}}\,\textcolor{VGGreen}{(+1.78)}}
        & \mbox{\makebox[3em][r]{\textbf{43.34}}\,\textcolor{VGGreen}{(+9.27)}}
        & \mbox{\makebox[3em][r]{\textbf{78.18}}\,\textcolor{VGGreen}{(+0.56)}}
        & \mbox{\makebox[3em][r]{\textbf{57.70}}\,\textcolor{VGGreen}{(+2.30)}}
        & \mbox{\makebox[3em][r]{\textbf{60.52}}\,\textcolor{VGGreen}{(+0.71)}}
        & \mbox{\makebox[3em][r]{\textbf{15.79}}\,\textcolor{VGGreen}{(+2.47)}}
        & \mbox{\makebox[3em][r]{20.66}\,\textcolor{VGRed}{(-0.24)}}
        & \mbox{\makebox[3em][r]{\textbf{57.47}}\,\textcolor{VGGreen}{(+2.71)}} \\
        \bottomrule
    \end{tabularx}
\end{table*}

We evaluate \dataengine{} as a source of RLVR training data and as a benchmark. 
We report in-distribution results on \ladderbenchmark{} (Table~\ref{tab:in-task-main-8k}), transfer to 14 external benchmarks (Table~\ref{tab:qwen3-main-results}), and an extension  to another model family  Nemotron-Omni (Table~\ref{tab:nemotron-in-and-external}). Section~\ref{sec:analysis} then study where the gains come from: composition, adaptation to the policy, visual grounding, and how far frontier models are from saturating the benchmark.

\label{sec:compositional-results}

\paragraph{Models and training.}
Our primary model is Qwen3-VL-8B-Thinking. We train from its base checkpoint as well as from Qwen3-8B-DeltaThinker~\citep{jung2026deltapromptsescapingzerodeltatrap}, denoted DeltaPrompt in the tables. DeltaPrompt is an 8B Qwen3-VL model trained by on-policy distillation from Qwen3-VL-235B-Thinking on synthetic prompts.
We train with GRPO using  answer correctness and output-format rewards, weighted 0.9 and 0.1, respectively. Both runs use 8 rollouts per prompt a temp=1.0, a lr $10^{-6}$, and a KL coeff of
  $10^{-3}$. For base and DeltaPrompt
  initializations, we use 32 and 64 prompts per
  batch, with response limits of 8,192 and 6,144
  tokens, respectively. The curriculum unlocks the
  next available difficulty level when an
  environment reaches at least 70\% cumulative
  accuracy over at least 16 rollouts at its
  highest unlocked level. Hand-design curriculum is a heuristic for control, and not a baseline. In our reference,it advances one level for epoch starting at D0. 

\textbf{Baselines.}  On the in-distribution held-out compositional benchmark, each baseline ablates one component of \dataengine{}. Text-only RLVE~\citep{zeng2026rlve} applies the same training recipe to text-only verifiable environments and removes the image. Direct source-task RLVR trains on the source-provided counts and questions and removes composition. D0-only trains on the same images and atomic questions at fixed difficulty and removes the curriculum. A static, hand-designed curriculum advances difficulty on a fixed step schedule and removes the dynamic adaptation to the policy (Tables~\ref{tab:in-task-main-8k}.  The DeltaPrompt checkpoint is the baseline for the distilled initialization,  and proprietary frontier models, evaluated zero-shot, provide reference points.

\textbf{Evaluation protocol and metrics.}\label{sec:evaluation-metrics}
Our primary in-domain evaluation uses \ladderbenchmark{}-Full (Section~\ref{sec:ladder}). Appendix~\ref{sec:mini-results} reports results on the 100-image \ladderbenchmark{}-MINI subset, which we also use for the fine-grained diagnostics in Appendix~\ref{sec:additional-analyses}. We sample five responses per question with an 8,192-token generation limit for Qwen and frontier models, and a 16,384-token limit for Nemotron-Omni. Final answers are extracted and scored against references using GPT-4o-mini.
\emph{Accuracy} is the \% of correct responses across all questions, evaluated with 5 samples per question. 
\emph{Proficiency} is computed as defined in~\ref{sec:ladder}. \emph{all levels passed} is the \% of trajectories that solve D0 to D7. Both pass@$k$ metrics average over all $k$-of-five response subsets. 
Parentheses for accuracy report the sample standard deviation across the five response runs. RL training settings,steps and hypers are all matched.

\begin{figure}[t]
    \centering
    \includegraphics[width=\linewidth]{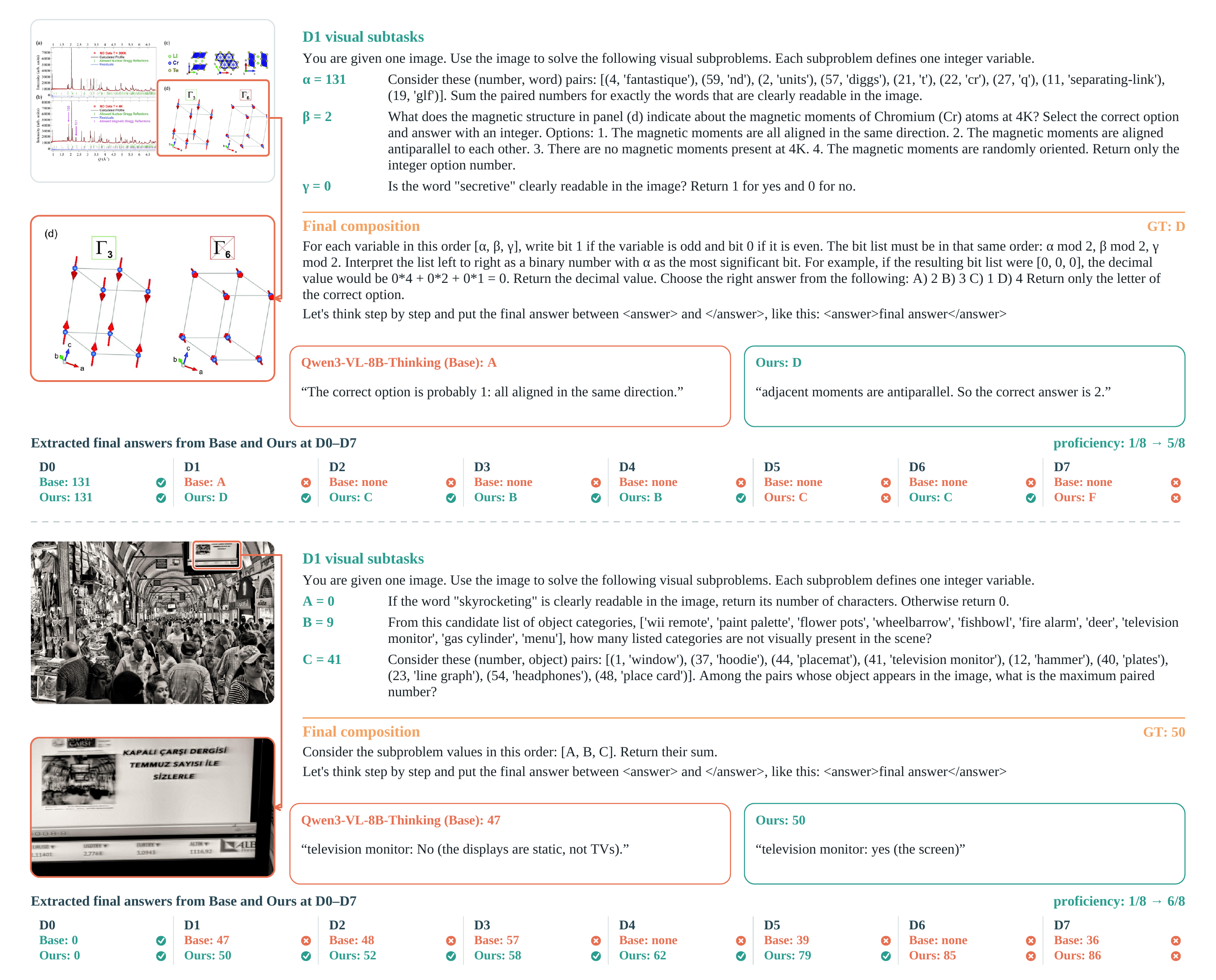}
    \vspace{-8mm}
    \caption{\textbf{Selected examples from the held-out \ladderbenchmark{}.} The top panel shows a scientific figure, and the bottom panel shows a natural image. Each panel presents the D1 visual subtasks, their final composition, response excerpts from Qwen3-VL-8B-Thinking before and after dynamic \dataengine{} training, and correctness across D0-D7 for one sampled response. Insets highlight visual evidence. Subtask values and ground-truth final answers are shown for reference and were not given to the models. Ladder entries labeled ``none'' indicate responses that ended during reasoning without a final answer, upon reaching the token output limit.}
    \label{fig:output-examples}
\vspace{-6mm}
\end{figure}

\textbf{Main Results.} \dataengine{} substantially improves compositional reasoning depth and overall accuracy (Table~\ref{tab:in-task-main-8k}). Applied to Qwen3-VL-8B-Thinking, accuracy increases from 53.11\% to 70.97\%. Pass@5 proficiency rises from 4.68 to 6.07 levels, and full-ladder completion increases from 40.5\% to 62.1\%. Initializing from the DeltaPrompt checkpoint further raises performance. Accuracy reaches 73.26\%, proficiency reaches 6.17, and full-ladder completion reaches 64.7\%.
Figure~\ref{fig:output-examples} illustrates how model D1 answers and proficiency differ between the base model and ours.
Figure~\ref{fig:visualgym-training-dynamics} shows the curriculum progression and held-out performance. 

\textbf{External Transfer.}
\label{sec:external-transfer}
We evaluate transfer across 14 benchmark settings. Table~\ref{tab:qwen3-main-results} summarizes selected benchmarks and the overall average, while Table~\ref{tab:qwen3-full-results} in the supplement reports the complete results.
We report the mean accuracy and standard error across five sampled responses per question.  We observed published baseline numbers depend on inference protocols, such as the LLM judge used for answer verification, and on incompatible evaluation-framework. For fariness,  we then rerun every model on every benchmark with VLMEvalKit at default settings for five independent runs. For CharXiv, where all models proved sensitive to answer extraction, GPT-6-Sol judges the full reasoning trajectory.

\textbf{Results.}
As shown in Table~\ref{tab:qwen3-full-results} (supplement), Dynamic \dataengine{} achieves higher reported scores than Base on 11 of 14 settings. The largest gain is on VisualProbe Hard, which increases by 11.70 percentage points from 23.58\% to 35.28\%. VisualProbe Easy improves by 7.37 points, while $V^\star$Bench and BabyVision each improve by 4.82 points. RLVR \dataengine{} scores higher than the distilled DeltaPrompt checkpoint on 13 of the 14 comparable settings. VisualProbe Hard rises by 13.20 points from 23.40\% to 36.60\%, Easy rises by 8.79 points, and Medium rises by 5.82 points.

\begin{table*}[t]
    \centering
    \caption{\textbf{Nemotron-Omni: Full In-Domain Performance and External Transfer.} In-domain evaluation uses \ladderbenchmark{}-Full with a 16,384-token output limit. 
    Accuracy reports the mean (sample SD) across five single-response runs.
    Proficiency counts consecutive levels passed starting from D0 (range: 0 to 8), and all levels passed is the percentage of images that pass every level. 
    External evaluation reports the mean (sample SD) across eight runs using VLMEvalKit. In-domain results for MINI are provided in Table~\ref{tab:nemotron-mini}.}
    \label{tab:nemotron-in-and-external}

    \tiny
    \setlength{\tabcolsep}{1.5pt}
    \renewcommand{\arraystretch}{1.08}

    \resizebox{\columnwidth}{!}{%
    \begin{tabular}{@{}lcccccccccc@{}}
        \toprule
        Model
        & \multicolumn{5}{c}{In-domain}
        & \multicolumn{5}{c}{External transfer (\%)} \\
        \cmidrule(lr){2-6}\cmidrule(lr){7-11}

        & Accuracy
        & \multicolumn{2}{c}{Proficiency}
        & \multicolumn{2}{c}{\shortstack{All levels\\passed (\%)}}
        & $V^\star$Bench
        & RWQA
        & CharXiv
        & HRBench
        & BabyVision \\
        \cmidrule(lr){3-4}\cmidrule(lr){5-6}

        & (\%)
        & pass@3
        & pass@5
        & pass@3
        & pass@5
        & & & & & \\
        \midrule

        Nemotron-Omni
        & 51.86 (0.30) & 4.26 & 4.90 & 30.3 & 40.3
        & 82.26 (1.17)
        & 75.80 (1.13)
        & 71.41 (0.70)
        & 76.02 (0.78)
        & 11.24 (1.42) \\

        \textbf{+ RL \dataengine{}}
        & \textbf{59.50 (0.41)} & \textbf{4.85} & \textbf{5.42} & \textbf{39.9} & \textbf{49.6}
        & \textbf{83.38 (1.58)}
        & \textbf{77.03 (0.46)}
        & \textbf{72.66 (0.88)}
        & \textbf{77.67 (1.03)}
        & \textbf{16.43 (1.82)} \\

        \bottomrule
    \end{tabular}%
    }

\end{table*}

\textbf{Extension to Nemotron-Omni}. We continue training on a version of Nemotron-Omni-30B for 100 steps with adaptive-difficulty. Training was done in NeMo RL~\cite{nemo-rl}, using 500 prompts per step, 16 rollouts per prompt ($T=0.8$), and a 16,384-token combined input/output limit. This is the default continual RLVR setting provided for this model. 
On \ladderbenchmark{}-Full, accuracy increases from 51.86\% to 59.50\%, pass@5 proficiency rises from 4.90 to 5.42, and pass@5 full-ladder completion rises from 40.3\% to 49.6\% (Table~\ref{tab:nemotron-in-and-external}). Table~\ref{tab:nemotron-mini} shows the in-domain results for MINI.
External transfer 
  shows gains across all five benchmarks (averaged over eight runs).

\subsection{Analysis}
\label{sec:analysis}

\textbf{Does compositional training with adaptive difficulty improve on D0-only training?}
Both the D0-only and full runs initialize from Qwen3-VL-8B-Thinking, use the same atomic task families, and draw examples from a shared pool of annotated images. On the held-out full ladder, the full run achieves 70.97\% accuracy and 62.1\% pass@5 full-ladder completion, compared to 55.98\% and 43.5\% for D0-only training (Table~\ref{tab:in-task-main-8k}).
\textbf{Does adapting difficulty to the policy matter?}
Both schedules train on \dataengine{} questions. A static dataset offers no difficulty to schedule. Both improve over the base model, but the adaptive schedule is better on the held-out ladder (Table~\ref{tab:in-task-main-8k}) and on most external settings (Table~\ref{tab:qwen3-full-results}), and requires no per-model schedule to tune.
\textbf{Do gains come from visual grounding, reasoning structure, or their combination?}
Text-only RLVR trains on symbolic questions without images, reaching 57.05\% accuracy. Direct Source-Task RLVR and D0-only training maintain visual input without multi-step composition, reaching 56.82\% and 55.98\%, respectively. The full system reaches 70.97\% (Table~\ref{tab:in-task-main-8k}).

\textbf{How do frontier models perform on the \ladderbenchmark{}?}
Frontier models achieve between 75.23\% and 85.09\% accuracy on the held-out ladder (Table~\ref{tab:in-task-main-8k}). GPT-6 Astra achieves the highest accuracy, while GPT-5.6 Sol achieves the highest pass@5 proficiency at 6.44 of eight levels. Even with five samples per question, no frontier model completes more than 71.4\% of the ladders under pass@5. Because the generator can compose additional atomic questions, future evaluations can extend the ladder beyond D7 to raise the difficulty ceiling as models advance.

\begin{figure}[!t]
    \centering
    \includegraphics[width=\linewidth]{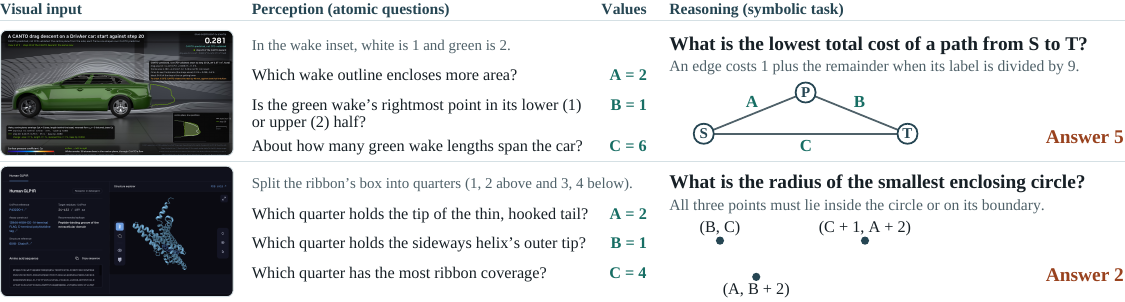}
    \captionsetup{skip=2pt,font=small}
    \caption{\textbf{Additional Qualitative Examples. }
        For each image, \dataengine{} asks atomic questions whose
        answers are read from the image (e.g., A, B, and C), then
        a symbolic task whose answer is computed from those values
        and verified.}
    \label{fig:qualitative-results}
\end{figure}
\textbf{Additional diagnostics.}
We evaluate additional diagnostics on the 100-image \ladderbenchmark{}-MINI subset (Appendix~\ref{sec:mini-results}, Table~\ref{tab:in-task-mini}), where Base achieves 49.95\% accuracy and adaptive training reaches 72.25\% at 8K tokens. A seven-annotator audit across 50 MINI images marked only 2.17\% of atomic labels as incorrect. Removing the five flagged ladders changes pass@5 proficiency by at most 0.11 levels and preserves the ranking of the five evaluated models (Appendix~\ref{sec:human-audit}). Within composed D1--D7 responses on MINI, stated atomic accuracy improves from 78.6\% to 88.6\% (Appendix~\ref{sec:intermediate-analysis}), with gains at every level from D0 to D7 (Appendix~\ref{sec:per-level-bootstrap}). Increasing the Base output budget on MINI up to 64K tokens still plateaus below 60\% accuracy, well below adaptive training at 8K tokens (Appendix~\ref{sec:output-budget-sweep}). These gains also hold on the 88 non-aggregation symbolic ladders in MINI (+24.2 points; Appendix~\ref{sec:program-split}). Additional qualitative results are also shown in Figure~\ref{fig:qualitative-results}.

\section{Related Work}
\label{sec:related-work}
\textbf{Environment Generation and RL Training.}
Reasoning Gym~\citep{reasoninggym} provides procedurally generated reasoning tasks with verifiable rewards and configurable difficulty for training and evaluating language models.
RLVE~\citep{zeng2026rlve} further adapts each environment's difficulty distribution to the evolving policy.
Algorithmic advances such as
DAPO~\citep{dapo}, including group-relative optimization and filtering of uninformative rollout groups, are complementary to the construction of suitable training problems.
Our contribution centers on visual data. We first empirically diagnose the limitations of static questions for RLVR and develop a representation that turns existing images, annotations, and executable reasoning programs into adaptive datasets.

\textbf{Visual Reasoning Data Generation}
GQA~\citep{hudson2018gqa} generates questions and functional programs over real-image scene graphs, but packages these questions into a fixed dataset without policy-adaptive generation.
CLEVR~\citep{johnson2017clevr} obtains verifiable supervision from procedurally generated scenes. Concurrent work TRON~\citep{tron} incorporates such generation into adaptive visual RL environments. Both construct synthetic visual inputs.
DeltaPrompts~\citep{jung2026deltapromptsescapingzerodeltatrap} synthesizes questions over existing images  but relies on teacher-consistency filtering and fixes the resulting question set before training.
In contrast, VisualReasoningGym reuses  existing images and available annotations in a verifiable reasoning program. Policy-adaptive question generation, allows the same visual resources to support informative questions 
for continous learning using RLVR.

\textbf{Compositional Synthesis and Adaptive Multimodal RL.}
Prior methods synthesize compositional or difficulty-controlled training data via offline LLM question recomposition or generation using captions and additional metadata  (LGT~\citep{lgt}, LPT~\cite{liao2025longperceptualthoughtsdistillingsystem2reasoning}), offline prompt composition (Composition-RL~\citep{composition-rl}), factor recomposition with process rewards (COGS~\citep{cogs}), answer-preserving visual variations (SynthRL~\citep{synthrl}), and difficulty-adaptive advantage weighting (DIVA-GRPO~\citep{diva-grpo}). 
Other work synthesizes new RLVR problems once existing ones stop providing learning signal~\citep{lu2026magicbeanstalkescapingrlvrzero,lu2026goldengoosesimpletrick} or re-annotates fixed robot demonstrations with dense language~\citep{kim2026instructrobotdenselanguage}.
Separate lines of work curate large multimodal corpora (Bee~\citep{bee}), answer multiple uncombined text-VQA questions in a single pass (MQMA~\citep{mqma}) or search over sub-questions at test time (Socratic-MCTS~\citep{acuna2025socraticmctstesttimevisualreasoning}). In contrast, \dataengine{} executes programs over grounded integer atomic answers to produce exact targets, and it adapts composition size online from rollouts without modifying the RL algorithm.

\section{Conclusion}
We show that the learning value of a visual question depends on the target policy  and can diminish during training, even when its image and annotations remain useful. \dataengine{} represents a visual dataset as a generative process. It reuses existing datasets to compose grounded atomic questions into  reasoning programs, with difficulty adapted to the policy. On \ladderbenchmark{}-Full, this raises the accuracy of the base model from 53.11\% to 70.97\% and its pass@5 compositional proficiency from 4.68 to 6.07 levels. We additionally show the gains transfer to 11/14 external benchmarks and to multiple model families of different sizes (e.g. Qwen-3-VL and Nemotron-Omni).

\section*{Acknowledgments}
We thank Jonathan Lorraine, Jialiang Wang,  Hyunwoo Kim, Yujin Kim, and Apurva Gandhi for feedback on the human audit, useful discussions, and help preparing the scientific visualizations.

\clearpage
\begingroup
\raggedright
\sloppy
\makeatletter
\renewcommand{\bibsection}{%
  \par\noindent{\headingfont\refname}\par\vspace{5pt}%
}
\setlength{\bibhang}{0pt}
\renewcommand\@bibsetup[1]{%
  \setlength{\leftmargin}{0pt}%
  \setlength{\itemindent}{0pt}%
  \setlength{\labelwidth}{0pt}%
  \setlength{\labelsep}{0pt}%
  \setlength{\listparindent}{0pt}%
  \setlength{\itemsep}{\bibsep}%
  \setlength{\parsep}{\z@}%
}
\makeatother
\setlength{\emergencystretch}{3em}
\Urlmuskip=0mu plus 1mu\relax
\bibliographystyle{plainnat}
\bibliography{main}

@misc{nemo-rl,
title = {NeMo RL: A Scalable and Efficient Post-Training Library},
howpublished = {\url{https://github.com/NVIDIA-NeMo/RL}},
year = {2025},
note = {GitHub repository},
}

@misc{liao2025longperceptualthoughtsdistillingsystem2reasoning,
      title={LongPerceptualThoughts: Distilling System-2 Reasoning for System-1 Perception}, 
      author={Yuan-Hong Liao and Sven Elflein and Liu He and Laura Leal-Taixé and Yejin Choi and Sanja Fidler and David Acuna},
      year={2025},
      eprint={2504.15362},
      archivePrefix={arXiv},
      primaryClass={cs.CV},
      url={https://arxiv.org/abs/2504.15362}, 
}

@misc{lu2026magicbeanstalkescapingrlvrzero,
      title={MagicBeanStalk: Escaping the RLVR Zero Advantage Trap with Recursive Data Synthesis}, 
      author={Ximing Lu and Aviral Kumar and Jan Kautz and Yejin Choi and David Acuna},
      year={2026},
      eprint={2610.12659},
      archivePrefix={arXiv},
      primaryClass={cs.AI},
      url={https://arxiv.org/abs/2610.12659}, 
}

@misc{lu2026goldengoosesimpletrick,
      title={Golden Goose: A Simple Trick to Synthesize Unlimited RLVR Tasks from Unverifiable Internet Text}, 
      author={Ximing Lu and David Acuna and Jaehun Jung and Jian Hu and Di Zhang and Shizhe Diao and Yunheng Zou and Shaokun Zhang and Brandon Cui and Mingjie Liu and Hyunwoo Kim and Prithviraj Ammanabrolu and Jan Kautz and Yi Dong and Yejin Choi},
      year={2026},
      eprint={2601.22975},
      archivePrefix={arXiv},
      primaryClass={cs.AI},
      url={https://arxiv.org/abs/2601.22975}, 
}

@misc{acuna2025socraticmctstesttimevisualreasoning,
      title={Socratic-MCTS: Test-Time Visual Reasoning by Asking the Right Questions}, 
      author={David Acuna and Ximing Lu and Jaehun Jung and Hyunwoo Kim and Amlan Kar and Sanja Fidler and Yejin Choi},
      year={2025},
      eprint={2506.08927},
      archivePrefix={arXiv},
      primaryClass={cs.CV},
      url={https://arxiv.org/abs/2506.08927}, 
}

@inproceedings{metasim,
title={Meta-Sim: Learning to Generate Synthetic Datasets},
author={Kar, Amlan and Prakash, Aayush and Liu, Ming-Yu and Cameracci, Eric and Yuan, Justin and Rusiniak, Matt and Acuna, David and Torralba, Antonio and Fidler, Sanja},
booktitle={ICCV},
year={2019}
}

@misc{kim2026instructrobotdenselanguage,
      title={How to Instruct Your Robot: Dense Language Annotations Power Robot Policy Learning}, 
      author={Bosung Kim and Ruiyi Wang and David Acuna and Jaehun Jung and Alexander Trevithick and Brandon Cui and Yejin Choi and Prithviraj Ammanabrolu},
      year={2026},
      eprint={2605.17077},
      archivePrefix={arXiv},
      primaryClass={cs.RO},
      url={https://arxiv.org/abs/2605.17077}, 
}

@article{deepseekmath,
  title={Deepseekmath: Pushing the limits of mathematical reasoning in open language models},
  author={Shao, Zhihong and Wang, Peiyi and Zhu, Qihao and Xu, Runxin and Song, Junxiao and Bi, Xiao and Zhang, Haowei and Zhang, Mingchuan and Li, YK and Wu, Yang and others},
  journal={arXiv preprint arXiv:2402.03300},
  year={2024}
}

@article{zhao2026absolute,
  title={Absolute zero: Reinforced self-play reasoning with zero data},
  author={Zhao, Andrew and Wu, Yiran and Wu, Tong and Xu, Quentin and Yue, Yang and Lin, Matthieu and Wang, Shenzhi and Wu, Qingyun and Zheng, Zilong and Huang, Gao},
  journal={Advances in Neural Information Processing Systems},
  volume={38},
  pages={105816--105879},
  year={2026}
}

@article{reasoninggym,
  title={Reasoning gym: Reasoning environments for reinforcement learning with verifiable rewards},
  author={Stojanovski, Zafir and Stanley, Oliver and Sharratt, Joe and Jones, Richard and Adefioye, Abdulhakeem and Kaddour, Jean and K{\"o}pf, Andreas},
  journal={Advances in Neural Information Processing Systems},
  volume={38},
  year={2026}
}

@inproceedings{johnson2017clevr,
  title={Clevr: A diagnostic dataset for compositional language and elementary visual reasoning},
  author={Johnson, Justin and Hariharan, Bharath and Van Der Maaten, Laurens and Fei-Fei, Li and Lawrence Zitnick, C and Girshick, Ross},
  booktitle={Proceedings of the IEEE conference on computer vision and pattern recognition},
  pages={2901--2910},
  year={2017}
}

@article{dapo,
  title={Dapo: An open-source llm reinforcement learning system at scale},
  author={Yu, Qiying and Zhang, Zheng and Zhu, Ruofei and Yuan, Yufeng and Zuo, Xiaochen and Yue, Yu and Dai, Weinan and Fan, Tiantian and Liu, Gaohong and Liu, Lingjun and others},
  journal={Advances in Neural Information Processing Systems},
  volume={38},
  pages={113222--113244},
  year={2026}
}

@inproceedings{antol2015vqa,
  title={Vqa: Visual question answering},
  author={Antol, Stanislaw and Agrawal, Aishwarya and Lu, Jiasen and Mitchell, Margaret and Batra, Dhruv and Zitnick, C Lawrence and Parikh, Devi},
  booktitle={Proceedings of the IEEE international conference on computer vision},
  pages={2425--2433},
  year={2015}
}

@misc{gkd,
      title={On-Policy Distillation of Language Models: Learning from Self-Generated Mistakes}, 
      author={Rishabh Agarwal and Nino Vieillard and Yongchao Zhou and Piotr Stanczyk and Sabela Ramos and Matthieu Geist and Olivier Bachem},
      year={2024},
      eprint={2306.13649},
      archivePrefix={arXiv},
      primaryClass={cs.LG},
      url={https://arxiv.org/abs/2306.13649}, 
}

@misc{opsd,
      title={Self-Distilled Reasoner: On-Policy Self-Distillation for Large Language Models}, 
      author={Siyan Zhao and Zhihui Xie and Mengchen Liu and Jing Huang and Guan Pang and Feiyu Chen and Aditya Grover},
      year={2026},
      eprint={2601.18734},
      archivePrefix={arXiv},
      primaryClass={cs.LG},
      url={https://arxiv.org/abs/2601.18734}, 
}

@misc{finevision,
      title={FineVision: Open Data Is All You Need}, 
      author={Luis Wiedmann and Orr Zohar and Amir Mahla and Xiaohan Wang and Rui Li and Thibaud Frere and Leandro von Werra and Aritra Roy Gosthipaty and Andrés Marafioti},
      year={2025},
      eprint={2510.17269},
      archivePrefix={arXiv},
      primaryClass={cs.CV},
      url={https://arxiv.org/abs/2510.17269}, 
}

@misc{bee,
      title={Bee: A High-Quality Corpus and Full-Stack Suite to Unlock Advanced Fully Open MLLMs}, 
      author={Yi Zhang and Bolin Ni and Xin-Sheng Chen and Heng-Rui Zhang and Yongming Rao and Houwen Peng and Qinglin Lu and Han Hu and Meng-Hao Guo and Shi-Min Hu},
      year={2026},
      eprint={2510.13795},
      archivePrefix={arXiv},
      primaryClass={cs.CV},
      url={https://arxiv.org/abs/2510.13795}, 
}

@misc{chartqa,
      title={ChartQA: A Benchmark for Question Answering about Charts with Visual and Logical Reasoning}, 
      author={Ahmed Masry and Do Xuan Long and Jia Qing Tan and Shafiq Joty and Enamul Hoque},
      year={2022},
      eprint={2203.10244},
      archivePrefix={arXiv},
      primaryClass={cs.CL},
      url={https://arxiv.org/abs/2203.10244}, 
}

@inproceedings{scivqa,
    title = "{S}ci{VQA} 2025: Overview of the First Scientific Visual Question Answering Shared Task",
    author = "Borisova, Ekaterina  and
      Rauscher, Nikolas  and
      Rehm, Georg",
    editor = "Ghosal, Tirthankar  and
      Mayr, Philipp  and
      Singh, Amanpreet  and
      Naik, Aakanksha  and
      Rehm, Georg  and
      Freitag, Dayne  and
      Li, Dan  and
      Schimmler, Sonja  and
      De Waard, Anita",
    booktitle = "Proceedings of the Fifth Workshop on Scholarly Document Processing (SDP 2025)",
    month = jul,
    year = "2025",
    address = "Vienna, Austria",
    publisher = "Association for Computational Linguistics",
    url = "https://aclanthology.org/2025.sdp-1.18/",
    pages = "182--210",
    ISBN = "979-8-89176-265-7",
}

@misc{infovqa,
      title={InfographicVQA}, 
      author={Minesh Mathew and Viraj Bagal and Rubèn Pérez Tito and Dimosthenis Karatzas and Ernest Valveny and C. V Jawahar},
      year={2021},
      eprint={2104.12756},
      archivePrefix={arXiv},
      primaryClass={cs.CV},
      url={https://arxiv.org/abs/2104.12756}, 
}

@inproceedings{arxivqa,
      title = "Multimodal {A}r{X}iv: A Dataset for Improving Scientific Comprehension of Large Vision-Language Models",
      author = "Li, Lei  and
        Wang, Yuqi  and
        Xu, Runxin  and
        Wang, Peiyi  and
        Feng, Xiachong  and
        Kong, Lingpeng  and
        Liu, Qi",
      editor = "Ku, Lun-Wei  and
        Martins, Andre  and
        Srikumar, Vivek",
      booktitle = "Proceedings of the 62nd Annual Meeting of the Association for Computational Linguistics (Volume 1: Long Papers)",
      month = "aug",
      year = "2024",
      address = "Bangkok, Thailand",
      publisher = "Association for Computational Linguistics",
      url = "https://aclanthology.org/2024.acl-long.775",
      doi = "10.18653/v1/2024.acl-long.775",
      pages = "14369--14387"
}

@misc{charxiv,
      title={CharXiv: Charting Gaps in Realistic Chart Understanding in Multimodal LLMs}, 
      author={Zirui Wang and Mengzhou Xia and Luxi He and Howard Chen and Yitao Liu and Richard Zhu and Kaiqu Liang and Xindi Wu and Haotian Liu and Sadhika Malladi and Alexis Chevalier and Sanjeev Arora and Danqi Chen},
      year={2024},
      eprint={2406.18521},
      archivePrefix={arXiv},
      primaryClass={cs.CL},
      url={https://arxiv.org/abs/2406.18521}, 
}

@misc{revisual-r1,
      title={Advancing Multimodal Reasoning: From Optimized Cold Start to Staged Reinforcement Learning}, 
      author={Shuang Chen and Yue Guo and Zhaochen Su and Yafu Li and Yulun Wu and Jiacheng Chen and Jiayu Chen and Weijie Wang and Xiaoye Qu and Yu Cheng},
      year={2026},
      eprint={2506.04207},
      archivePrefix={arXiv},
      primaryClass={cs.LG},
      url={https://arxiv.org/abs/2506.04207}, 
}

@misc{vision-r1,
      title={Vision-R1: Incentivizing Reasoning Capability in Multimodal Large Language Models}, 
      author={Wenxuan Huang and Bohan Jia and Zijie Zhai and Shaosheng Cao and Zheyu Ye and Fei Zhao and Zhe Xu and Xu Tang and Yao Hu and Shaohui Lin},
      year={2026},
      eprint={2503.06749},
      archivePrefix={arXiv},
      primaryClass={cs.CV},
      url={https://arxiv.org/abs/2503.06749}, 
}

@misc{logicvista,
      title={LogicVista: Multimodal LLM Logical Reasoning Benchmark in Visual Contexts}, 
      author={Yijia Xiao and Edward Sun and Tianyu Liu and Wei Wang},
      year={2024},
      eprint={2407.04973},
      archivePrefix={arXiv},
      primaryClass={cs.AI},
      url={https://arxiv.org/abs/2407.04973}, 
}

@misc{deepeyes,
      title={DeepEyes: Incentivizing "Thinking with Images" via Reinforcement Learning}, 
      author={Ziwei Zheng and Michael Yang and Jack Hong and Chenxiao Zhao and Guohai Xu and Le Yang and Chao Shen and Xing Yu},
      year={2026},
      eprint={2505.14362},
      archivePrefix={arXiv},
      primaryClass={cs.CV},
      url={https://arxiv.org/abs/2505.14362}, 
}

@misc{visualprobe,
      title={Mini-o3: Scaling Up Reasoning Patterns and Interaction Turns for Visual Search}, 
      author={Xin Lai and Junyi Li and Wei Li and Tao Liu and Tianjian Li and Hengshuang Zhao},
      year={2025},
      eprint={2509.07969},
      archivePrefix={arXiv},
      primaryClass={cs.CV},
      url={https://arxiv.org/abs/2509.07969}, 
}

@misc{vero,
      title={Vero: An Open RL Recipe for General Visual Reasoning}, 
      author={Gabriel Sarch and Linrong Cai and Qunzhong Wang and Haoyang Wu and Danqi Chen and Zhuang Liu},
      year={2026},
      eprint={2604.04917},
      archivePrefix={arXiv},
      primaryClass={cs.CV},
      url={https://arxiv.org/abs/2604.04917}, 
}

@misc{lgt,
      title={Long Grounded Thoughts: Synthesizing Visual Problems and Reasoning Chains at Scale}, 
      author={David Acuna and Chao-Han Huck Yang and Yuntian Deng and Jaehun Jung and Ximing Lu and Prithviraj Ammanabrolu and Hyunwoo Kim and Yuan-Hong Liao and Yejin Choi},
      year={2026},
      eprint={2511.05705},
      archivePrefix={arXiv},
      primaryClass={cs.CV},
      url={https://arxiv.org/abs/2511.05705}, 
}

@misc{jung2026deltapromptsescapingzerodeltatrap,
      title={DeltaPrompts: Escaping the Zero-Delta Trap in Multimodal Distillation}, 
      author={Jaehun Jung and Hyunwoo Kim and Brandon Cui and Ximing Lu and David Acuna and Prithviraj Ammanabrolu and Yejin Choi},
      year={2026},
      eprint={2605.15532},
      archivePrefix={arXiv},
      primaryClass={cs.LG},
      url={https://arxiv.org/abs/2605.15532}, 
}

@article{tron,
  title={TRON: Targeted Rule-Verifiable Online Environments for Visual Reasoning RL},
  author={Yang, Tianze and Shi, Yucheng and Sun, Ruitong and Huang, Jingyuan and Liu, Ninghao and Sun, Jin},
  journal={arXiv preprint arXiv:2606.01599},
  year={2026}
}

@inproceedings{zeng2026rlve,
  title={RLVE: Scaling Up Reinforcement Learning for Language Models with Adaptive Verifiable Environments},
  author={Zeng, Zhiyuan and Ivison, Hamish and Wang, Yiping and Yuan, Lifan and Li, Shuyue Stella and Ye, Zhuorui and Li, Siting and He, Jacqueline and Zhou, Runlong and Chen, Tong and Zhao, Chenyang and Tsvetkov, Yulia and Du, Simon Shaolei and Jaques, Natasha and Peng, Hao and Koh, Pang Wei and Hajishirzi, Hannaneh},
  booktitle={International Conference on Machine Learning (ICML)},
  year={2026}
}

@article{hudson2018gqa,
    title={GQA: A New Dataset for Real-World Visual Reasoning 
    and Compositional Question Answering},
    author={Hudson, Drew A and Manning, Christopher D},
    journal={Conference on Computer Vision and Pattern Recognition (CVPR)},
    year={2019}
}

@misc{okvqa,
      title={A-OKVQA: A Benchmark for Visual Question Answering using World Knowledge}, 
      author={Dustin Schwenk and Apoorv Khandelwal and Christopher Clark and Kenneth Marino and Roozbeh Mottaghi},
      year={2022},
      eprint={2206.01718},
      archivePrefix={arXiv},
      primaryClass={cs.CV},
      url={https://arxiv.org/abs/2206.01718}, 
}

@inproceedings{fsc147,
author = {Viresh Ranjan and Udbhav Sharma and Thu Nguyen and Minh Hoai},
title = {Learning To Count Everything},
year = {2021},
booktitle = {Proceedings of the {IEEE/CVF} Conference on Computer Vision and Pattern Recognition (CVPR)},
}

@inproceedings{cogs,
  title={Composition-Grounded Data Synthesis for Visual Reasoning},
  author={Xinyi Gu and Jiayuan Mao and Zhang-Wei Hong and Zhuoran Yu and Pengyuan Li and Dhiraj Joshi and Rogerio Feris and Zexue He},
  booktitle={International Conference on Learning Representations (ICLR)},
  pages={42942--42966},
  year={2026},
  url={https://proceedings.iclr.cc/paper_files/paper/2026/hash/4733cee6af505d5e2782a1dc499c0d7e-Abstract-Conference.html}
}

@inproceedings{composition-rl,
  title={Composition-{RL}: Compose Your Verifiable Prompts for Reinforcement Learning of Large Language Models},
  author={Xin Xu and Clive Bai and Kai Yang and Tianhao Chen and Yuchen Cai and Yangkun Chen and Weijie Liu and Hao Chen and Yang Wang and Saiyong Yang and Can Yang},
  booktitle={Advances in Neural Information Processing Systems (NeurIPS)},
  year={2026},
  url={https://arxiv.org/abs/2602.12036}
}

@inproceedings{synthrl,
  title={{S}ynth{RL}: Scaling Visual Reasoning with Verifiable Data Synthesis},
  author={Zijian Wu and Jinjie Ni and Xiangyan Liu and Zichen Liu and Hang Yan and Michael Qizhe Shieh},
  booktitle={Findings of the Association for Computational Linguistics: ACL 2026},
  pages={42456--42476},
  publisher={Association for Computational Linguistics},
  year={2026},
  url={https://aclanthology.org/2026.findings-acl.2107/}
}

@inproceedings{diva-grpo,
  title={{DIVA-GRPO}: Enhancing Multimodal Reasoning through Difficulty-Adaptive Variant Advantage},
  author={Haowen Gao and Zhenyu Zhang and Liang Pang and Fangda Guo and Hongjian Dou and Guannan Lv and Shaoguo Liu and Tingting Gao and Huawei Shen and Xueqi Cheng},
  booktitle={International Conference on Learning Representations (ICLR)},
  pages={34756--34790},
  year={2026},
  url={https://proceedings.iclr.cc/paper_files/paper/2026/hash/3adaa3ccd68cf934455f871f95cc95de-Abstract-Conference.html}
}

@inproceedings{mqma,
  title={Multiple-Question Multiple-Answer Text-{VQA}},
  author={Peng Tang and Srikar Appalaraju and R. Manmatha and Yusheng Xie and Vijay Mahadevan},
  booktitle={Proceedings of the 2024 Conference of the North American Chapter of the Association for Computational Linguistics: Human Language Technologies (Volume 6: Industry Track)},
  pages={73--88},
  publisher={Association for Computational Linguistics},
  year={2024},
  url={https://aclanthology.org/2024.naacl-industry.7/}
}
\endgroup

\clearpage
\appendix
\section{Source Dataset Composition}
\label{sec:source-dataset-composition}

We draw training images from nine sources: A-OKVQA~\cite{okvqa}, ArxivQA~\cite{arxivqa},
DeepEyes-Datasets-47k~\cite{deepeyes}, DeltaPrompts~\cite{jung2026deltapromptsescapingzerodeltatrap}, FSC147~\cite{fsc147}, InfoVQA~\cite{infovqa}, SciVQA~\cite{scivqa}, VisualProbe~\cite{visualprobe} (only the training split), and
Scientific Plots. At each difficulty level, the planner samples these sources with
roughly equal frequency.

\begin{table}[t]
    \centering
    \caption{\textbf{Visual content across source datasets.} Sources cover natural scenes, scientific figures, mixed visual reasoning, counting scenes, infographics, and documents.}
    \label{tab:source-dataset-distribution}
    \footnotesize
    \begin{tabular}{@{}ll@{}}
        \toprule
        Source dataset & Visual content \\
        \midrule
        A-OKVQA & Natural scenes \\
        ArxivQA & Scientific figures \\
        DeepEyes-Datasets-47k & Mixed visual reasoning \\
        DeltaPrompts & Mixed visual reasoning \\
        FSC147 & Natural counting scenes \\
        InfoVQA & Infographics and documents \\
        SciVQA & Scientific figures \\
        VisualProbe & Mixed visual reasoning \\
        Scientific Plots & Private collection of matplotlib figures \\
        \bottomrule
    \end{tabular}
\end{table}

\begin{table}[t]
    \centering
    \caption{\textbf{\ladderbenchmark{}-MINI task composition.} Distribution of visual subtasks and final compositional operations across the 100 difficulty-7 trajectories in \ladderbenchmark{}-MINI, the 100-image subset of \ladderbenchmark{}-Full. Each trajectory consists of nine visual subtasks and one final operation.}
    \label{tab:evaluation-task-composition}
    \footnotesize
    \begin{tabular}{@{}p{0.64\columnwidth}rr@{}}
        \toprule
        Category & Count & Share \\
        \midrule
        \multicolumn{3}{@{}l}{\textit{Visual subtasks}} \\
        Text and OCR operations & 550 & 61.1\% \\
        Source-provided visual QA & 141 & 15.7\% \\
        Object counting, presence, area, and spatial relations & 107 & 11.9\% \\
        Color recognition and comparison & 102 & 11.3\% \\
        \textbf{Total} & \textbf{900} & \textbf{100.0\%} \\
        \midrule
        \multicolumn{3}{@{}l}{\textit{Final compositional operations}} \\
        Aggregation and ordering & 46 & 46.0\% \\
        Arithmetic, algebra, and logic & 30 & 30.0\% \\
        Optimization and combinatorics & 24 & 24.0\% \\
        \textbf{Total} & \textbf{100} & \textbf{100.0\%} \\
        \bottomrule
    \end{tabular}
\end{table}

The train and evaluation pools are disjoint at the image level. Reusing an
image within one split is allowed because an annotation can support many task
compositions. Least-used eligible image sampling spreads this reuse across the
available pool.

\section{Implementation and Reproducibility Details}
\label{sec:implementation-details}

This section records the settings that determine annotations, task
eligibility, and dataset composition.

\subsection{Annotation Configuration}

We use GPT-5.5 for perceptual annotation and for converting source questions
to integer-valued supervision. Images are resized to at most 1,600 pixels on
their longest side before inference. The maximum response length is 1,200
tokens. The annotation prompt requests at most 32 discrete object categories
and at most 64 visible instances per category.

SAM~3 performs open-vocabulary instance segmentation with confidence threshold
0.5. We retain a predicted category only when its VLM count equals its number
of nonempty SAM~3 masks. Accepted masks determine instance bounding boxes and
visible areas. Source-provided counts are merged afterward and remain valid
without masks.

For sources with meaningful scene depth, we run
\texttt{depth-anything/DA3-SMALL} at processing resolution 504. We use relative
depth only for comparisons within object masks. We do not treat it as metric
distance. Depth is omitted when a dataset sidecar disables it and for sources
whose images do not support meaningful scene depth.

We estimate the dominant image color after applying orientation metadata and
converting the image to RGB. The image is thumbnailed to fit within
\(160\!\times\!160\), quantized to eight colors with median-cut quantization,
and assigned its most frequent color.

\subsection{Converted-Question Screening}

We assess converted questions with
\texttt{qwen3-vl-235b-a22b-instruct}. Each question receives five trials at
temperature 0.7. The assessor sees an image resized to at most 1,280 pixels on
its longest side. We retain a question if at least one trial is correct.
DeltaPrompts uses source-provided teacher-consensus answers and does not require
this additional assessment.

For multiple-choice source questions, the sidecar stores the correct option and
distractors separately. At task generation time, a seeded random generator
reshuffles the options and recomputes the one-based target index. The answer
position therefore changes across samples to avoid bias.

\subsection{Task Eligibility and Image Rendering}

Each atomic family declares the evidence it requires. Count-only supervision
can instantiate counting tasks. Area, position, region, instance-color, and
depth tasks require the corresponding geometric metadata. Negative object and
word candidates (distractors) come from vocabularies collected across the annotated corpus.

Six active families may modify the rendered image:
\taskkind{boxed_object_index}, \taskkind{outlined_object_index},
\taskkind{pointed_object_index}, \taskkind{marked_instance_region_index},
\taskkind{object_dominant_color_index}, and
\taskkind{object_dominant_color_pair}. A problem contains at most one such
family. In the bottom row of
Figure~\ref{fig:visual-gym-overview}, for example, the
\taskkind{outlined_object_index} atomic task outlines an oyster to identify the
queried object. 

\subsection{Dataset Construction}

We generate training data across difficulty levels \(d=0,\ldots,7\). Each level is planned independently
with a fixed seed. Rows at the same index retain the same symbolic environment
family across levels. Their images and atomic tasks are sampled independently.
This keeps the reasoning-family schedule stable while increasing visual and
task diversity.
In contrast, the evaluation ladder fixes each image across levels and uses nested atomic-task prefixes, as described in Section~\ref{sec:ladder}.

Before row generation, images are assigned to source-stratified, disjoint
training and evaluation pools. The split and all task choices use seed 0. A
cached support index records every atomic family available for each image. For
each difficulty, the planner selects source datasets with near-uniform
frequency and favors atomic families with the lowest current count. It then
chooses among the least-used images that support the selected task set.

Datasets with normalized source questions contribute at least one
\taskkind{ground_truth_numeric_question} to every selected row. When an image
contains several valid questions, the planner fills as many atomic slots as
possible with distinct source questions before adding generated tasks. The
planner allows at most one image-modifying family in the remaining slots.

The symbolic environment order cycles through all 47 registered forms: 26
direct-answer families and 21 automatically generated multiple-choice forms.
This gives each integer-valued base family near-equal direct and
multiple-choice representation. The five real-valued (float answers) families remain direct
answer only.

\section{Visual Atomic Tasks}
\label{sec:atomic-task-catalog}

Each atomic task asks a question about a single image and returns an integer answer derived from source supervision or image metadata. For example, \taskkind{instance_count} asks for the annotated count of an object category:

\begin{atomicexamplebox}
What is the number of instances of "egg" in the image?
\end{atomicexamplebox}

The \taskkind{ground_truth_numeric_question} task reuses questions from the source datasets. The examples below show one sample prompt from each source dataset.

\begin{atomicdatasetexamplebox}{A-OKVQA}
What time does the analog clock read? Express the time as a four-digit integer
in HHMM format, with no colon, and return only the integer.
\end{atomicdatasetexamplebox}

\begin{atomicdatasetexamplebox}{ArxivQA}
Which layer in figure (b) has the largest thickness? Select the correct option
and answer with an integer.\par\smallskip
Options:\newline
1. Ta-C60\newline
2. C60\newline
3. Fe-SiO\newline
4. Fe\par\smallskip
Return only the integer option number.
\end{atomicdatasetexamplebox}

\begin{atomicdatasetexamplebox}{DeepEyes-Datasets-47k}
Find the measure of angle JKL in the image. Return the measure as an integer
number of degrees.
\end{atomicdatasetexamplebox}

\begin{atomicdatasetexamplebox}{DeltaPrompts}
What is the sum of the numerical digits visible on the car's license plate?
Return the final answer as an integer.
\end{atomicdatasetexamplebox}

\begin{atomicdatasetexamplebox}{FSC147}
Count the number of clams in the image. Return the final answer as an integer.
\end{atomicdatasetexamplebox}

\begin{atomicdatasetexamplebox}{InfoVQA}
What is the IDI rank of the UK in 2012? Return the rank as an integer.
\end{atomicdatasetexamplebox}

\begin{atomicdatasetexamplebox}{SciVQA}
What percentage of the pie chart is orange? Return the percentage as an integer
without the percent sign.
\end{atomicdatasetexamplebox}

\begin{atomicdatasetexamplebox}{VisualProbe (train split)}
Is there a tree to the right of the house with the red roof? Answer 1 for yes
and 0 for no. Return only the integer.
\end{atomicdatasetexamplebox}

Other atomic tasks evaluate different visual cues. \taskkind{visible_word_count} counts readable words from a candidate list. \taskkind{marked_instance_region_index} marks an object instance with an arrow and returns the one-based index of the listed image quadrant containing most of its segmented pixels. \taskkind{object_depth_extreme_choice} compares the nearest or farthest masked depth points of two object categories and returns the sampled integer assigned to the category satisfying the requested relation.

\section{Final Symbolic Composition Tasks}
\label{sec:final-task-catalog}

Final composition tasks compute the target value by executing a program over the integer answers to visual atomic questions. For example, \taskkind{affine_expression} combines multiple atomic answers, e.g., A, B, and C, using sampled coefficients and a constant:

\begin{atomicexamplebox}
{\footnotesize\raggedright\texttt{Final task: Compute the value of this arithmetic expression: -2*A - 3*B - 2*C + 2.}\par}
\end{atomicexamplebox}

Other composition tasks use atomic answers differently.
\taskkind{weighted_graph_shortest_path} sets edge costs in a small undirected
graph from atomic answers and returns the shortest-path cost.
\taskkind{knapsack_value} uses atomic answers to define item weights, values,
and capacity, returning the maximum feasible value.
\taskkind{fractional_selection_ratio} selects a fixed number of items to
maximize the ratio of total numerators to total denominators and returns the
rounded result.

\section{Results on \ladderbenchmark{}-MINI}
\label{sec:mini-results}

The \ladderbenchmark{}-MINI subset contains 100 images and 800 questions. It is included unchanged in the 1,000-image, 8,000-question \ladderbenchmark{}-Full benchmark, preserving the same source proportions. The main text reports results on Full, while Tables~\ref{tab:in-task-mini} and~\ref{tab:nemotron-mini} provide MINI results for comparison. Appendix~\ref{sec:additional-analyses} also uses MINI for fine-grained diagnostic analyses.

\begin{table*}[t]
    \centering
        \vspace{-10pt}
        \caption{\textbf{In-domain compositional reasoning on \ladderbenchmark{}-MINI.} This 100-image subset of \ladderbenchmark{}-Full (Table~\ref{tab:in-task-main-8k}) contains 800 questions across eight difficulty levels (D0--D7). Accuracy is averaged over five sampled responses per question, with parentheses showing the sample standard deviation across five single-response runs. Under pass@$k$, a level is passed if at least one of the $k$ responses is correct. Proficiency counts consecutive levels passed starting from D0, while all levels passed is the percentage of images that pass every level. Both pass@$k$ metrics average over all $k$-of-five response subsets, using the same subset across levels. Decoding settings match Table~\ref{tab:in-task-main-8k} with an 8,192-token limit. Frontier models are evaluated zero-shot for reference.}
        \vspace{8pt}
        \label{tab:in-task-mini}
        \centering
        \tiny
        \setlength{\tabcolsep}{3pt}
        \renewcommand{\arraystretch}{1.08}
        \resizebox{\linewidth}{!}{%
        \begin{tabular}{@{}lccccc@{}}
        \toprule
        Model & Accuracy & \multicolumn{2}{c}{Proficiency}
        & \multicolumn{2}{c}{All levels passed (\%)} \\
        \cmidrule(lr){3-4}\cmidrule(lr){5-6}
        & (\%) & pass@3 & pass@5 & pass@3 & pass@5 \\
        \midrule
        GPT-6 Astra & 89.70 (0.30) & 6.58 & 6.59 & 72.7 & 73.0 \\
        Gemini 3.8 Flash & 87.73 (0.34) & 6.56 & 6.70 & 71.0 & 73.0 \\
        GPT-5.6 Sol & 86.20 (0.91) & 6.43 & 6.60 & 69.8 & 73.0 \\
        Kimi K3 & 85.48 (0.58) & 6.35 & 6.48 & 67.6 & 69.0 \\
        Claude Opus 5 & 82.98 (0.27) & 6.19 & 6.32 & 63.6 & 66.0 \\
        Claude Opus 4.8 & 76.00 (0.52) & 5.68 & 5.91 & 55.6 & 59.0 \\
        Grok 4.6 & 79.10 (0.53) & 5.66 & 5.85 & 55.3 & 58.0 \\
        \midrule
        Qwen3-VL-8B-Instruct & 54.70 (1.93) & 3.94 & 4.57 & 30.1 & 40.0 \\
        Qwen3-VL-8B-Thinking (Base) & 49.95 (1.45) & 3.95 & 4.55 & 30.6 & 40.0 \\
        \midrule
         + RLVE (text-only RL) & 54.50 (1.39) & 4.29 & 4.78 & 32.9 & 37.0 \\
         + Direct Source-Task RLVR & 55.48 (0.81) & 4.36 & 4.85 & 35.6 & 44.0 \\
         + Base Questions - D0 only & 53.58 (0.96) & 4.33 & 4.83 & 33.7 & 41.0 \\

        \midrule
        \textbf{  +  Ours (hand-designed schedule)   }  & 65.65 (0.58)
  &5.19 & 5.74    & 46.6   &56.0 \\ 

        \textbf{  +  Ours  (adaptive schedule)  }
        & \textbf{72.25 (1.08)} & \textbf{5.79} & \textbf{6.19} & \textbf{55.5} & \textbf{64.0} \\

        \midrule
         DeltaPrompt & 54.83 (0.40) & 4.20 & 4.93 & 32.1 & 42.0 \\
         \textbf{+ Ours (adaptive schedule)}
        & \textbf{77.68 (1.20)} & \textbf{6.12} & \textbf{6.52} & \textbf{62.6} & \textbf{71.0} \\
        \bottomrule
        \end{tabular}%
        }
\end{table*}

\begin{table}[!htbp]
    \centering
    \caption{\textbf{Nemotron-Omni on \ladderbenchmark{}-MINI.} Results on the 100-image, 800-question subset with a 16,384-token output limit. Parentheses report sample standard deviations across response-index runs. Proficiency and all-level completion use the same subset pass@$k$ definitions as the main evaluation.}
    \label{tab:nemotron-mini}
    \footnotesize
    \setlength{\tabcolsep}{3pt}
    \begin{tabular}{@{}lccccc@{}}
        \toprule
        Model & Accuracy & \multicolumn{2}{c}{Proficiency}
        & \multicolumn{2}{c}{All levels passed (\%)} \\
        \cmidrule(lr){3-4}\cmidrule(lr){5-6}
        & (\%) & pass@3 & pass@5 & pass@3 & pass@5 \\
        \midrule
        Nemotron-Omni & 50.53 (0.55) & 4.23 & 5.10 & 30.9 & \textbf{46.0} \\
        \textbf{+ RL \dataengine{}} & \textbf{58.20 (1.07)} & \textbf{4.65} & \textbf{5.34} & \textbf{33.2} & 41.0 \\
        \bottomrule
    \end{tabular}
\end{table}

\section{Additional External Results}
\label{sec:additional-external-results}

Table~\ref{tab:qwen3-main-results} summarizes selected external benchmark results. Table~\ref{tab:qwen3-full-results} extends the comparison to all 14 benchmark settings and includes the hand-designed curriculum baseline.

\begin{table*}[t]
    \centering
    \caption{\textbf{External Transfer and Generalization to Existing Benchmarks.}
    Scores report mean accuracy (standard error) across five samples
    per question. Background colors mark the \textcolor{VGTeal!60!black}{best} and
    \textcolor{VGYellow!60!black}{second-best}. RWQA
    denotes RealWorldQA, and CharXiv uses the reasoning validation split.
    }
    \label{tab:qwen3-full-results}
    \tiny
    \renewcommand{\arraystretch}{1.15}
    \setlength{\aboverulesep}{0pt}
    \setlength{\belowrulesep}{0pt}
    \setlength{\tabcolsep}{4pt}
    \begin{tabularx}{\textwidth}{@{}l*{7}{>{\centering\arraybackslash}X}}
        \toprule
        Method
        & $V^\star$Bench
        & RWQA
        & MMVP
        & LogicVista
        & VisualProbe-E
        & VisualProbe-M
        & VisualProbe-H \\
        \midrule
        Base
        & 78.64 (0.61)
        & 72.92 (0.21)
        & 59.20 (1.06)
        & 64.07 (0.79)
        & 48.94 (1.21)
        & 25.90 (0.59)
        & 23.58 (0.73) \\
        \shortstack[l]{+Hand-designed curriculum}
        & 80.84 (0.61)
        & 74.90 (0.43)
        & 60.13 (0.93)
        & 65.46 (0.66)
        & 49.50 (1.57)
        & 27.91 (0.36)
        & 26.23 (1.62) \\
        + Dynamic \dataengine{}
        & \tablebest{83.46 (0.21)}
        & \tablebest{75.82 (0.22)}
        & \tablebest{64.00 (0.37)}
        & 63.22 (0.49)
        & \tablesecond{56.31 (0.73)}
        & \tablebest{32.69 (0.76)}
        & \tablesecond{35.28 (1.14)} \\
        \midrule
        DeltaPrompt
        & 81.57 (0.42)
        & 75.16 (0.13)
        & 62.00 (1.38)
        & \tablesecond{67.11 (0.77)}
        & 52.91 (0.17)
        & 25.90 (0.54)
        & 23.40 (1.17) \\
        +RLVR \dataengine{}
        & \tablesecond{83.35 (0.42)}
        & \tablesecond{75.42 (0.31)}
        & \tablesecond{62.13 (0.71)}
        & \tablebest{67.34 (0.37)}
        & \tablebest{61.70 (0.78)}
        & \tablesecond{31.72 (0.54)}
        & \tablebest{36.60 (0.63)} \\
        \bottomrule
    \end{tabularx}

    \vspace{4pt}
    \setlength{\tabcolsep}{2pt}
    \begin{tabularx}{\textwidth}{@{}l*{7}{>{\centering\arraybackslash}X}}
        \toprule
        Method
        & CharXiv
        & ZEROBench-sub
        & MMStar
        & MathVista-mini
        & ChartQAPro
        & HRBench4K
        & BabyVision \\
        \midrule
        Base
        & 53.40 (1.29)
        & 19.52 (0.51)
        & 73.04 (0.22)
        & 78.26 (0.32)
        & 56.97 (0.22)
        & 72.40 (0.40)
        & 10.82 (0.59) \\
        \shortstack[l]{+Hand-designed curriculum}
        & 53.80 (1.32)
        & \tablesecond{20.72 (0.94)}
        & \tablebest{74.25 (0.30)}
        & \tablesecond{78.98 (0.33)}
        & 56.55 (0.13)
        & 74.60 (0.30)
        & 13.35 (0.82) \\
        + Dynamic \dataengine{}
        & \tablesecond{56.64 (1.33)}
        & \tablesecond{20.72 (0.70)}
        & 72.20 (0.15)
        & 77.74 (0.27)
        & 59.20 (0.18)
        & 75.83 (0.32)
        & \tablesecond{15.64 (0.29)} \\
        \midrule
        DeltaPrompt
        & 55.40 (1.31)
        & \tablebest{20.90 (0.42)}
        & 72.67 (0.16)
        & 78.88 (0.40)
        & \tablesecond{59.81 (0.21)}
        & \tablesecond{77.62 (0.35)}
        & 13.32 (0.14) \\
        +RLVR \dataengine{}
        & \tablebest{57.70 (0.36)}
        & 20.66 (0.59)
        & \tablesecond{73.95 (0.22)}
        & \tablebest{79.52 (0.42)}
        & \tablebest{60.52 (0.32)}
        & \tablebest{78.18 (0.24)}
        & \tablebest{15.79 (0.36)} \\
        \bottomrule
    \end{tabularx}
\end{table*}

\section{Additional Validation and Diagnostics}
\label{sec:additional-analyses}

This section analyzes label quality, intermediate atomic accuracy, per-level performance, output-token budgets, and program families. All analyses use saved model responses on \ladderbenchmark{}-MINI (100 image environments, 800 questions, five responses per question). MINI is a 100-image subset of the 1,000-image \ladderbenchmark{}-Full benchmark with identical source proportions (Section~\ref{sec:ladder}; complete MINI results appear in Appendix~\ref{sec:mini-results}, Table~\ref{tab:in-task-mini}). Evaluating on MINI preserves the composition of Full while keeping human auditing, blind intermediate-answer extraction, and 64K-token re-evaluation tractable.

\subsection{Human Audit of Atomic Labels and Filtering Sensitivity}
\label{sec:human-audit}

To evaluate automatic atomic label quality, we audited 50 images from \ladderbenchmark{}-MINI sampled proportionally across source datasets. Seven annotators reviewed each image alongside its nine saved atomic question-answer pairs, labeling each pair as Correct, Incorrect, or Unsure, with optional corrections. We excluded final symbolic answers because executable programs compute them deterministically from atomic labels. Across all reviewed atomic questions, annotators marked only 2.17\% as incorrect.

To test whether label noise affects our conclusions, we evaluate filtering sensitivity on \ladderbenchmark{}-MINI. We identify every atomic question unanimously judged incorrect and remove its entire image ladder across all levels (D0--D7) along with the corresponding model responses. This removes 5 of the 100 image environments, leaving 95 images and 3,800 responses per model, with saved outputs and judgments unchanged. Table~\ref{tab:human-audit-filtering} compares scores before and after filtering for five representative models. Pass@5 proficiency changes by at most 0.11 levels, and the ranking among these five models does not change. We will use these human annotations to filter the flagged environments from the public benchmark.

\begin{table}[!htbp]
    \centering
    \caption{\textbf{Human-audit filtering sensitivity on \ladderbenchmark{}-MINI.} Results before and after removing the five image ladders with an atomic question unanimously judged incorrect by human annotators (reducing images from 100 to 95 and responses per model from 4,000 to 3,800, with saved outputs and judgments unchanged). The ranking among these five models is preserved, and pass@5 proficiency changes by at most 0.11 levels.}
    \label{tab:human-audit-filtering}
    \footnotesize
    \setlength{\tabcolsep}{6pt}
    \begin{tabular}{@{}lcc@{}}
        \toprule
        Model & Accuracy (\%) & Pass@5 proficiency \\
        \midrule
        Qwen3-VL-8B-Thinking (Base) & 49.95 $\rightarrow$ 50.47 & 4.55 $\rightarrow$ 4.66 \\
        + D0-only & 53.58 $\rightarrow$ 54.16 & 4.83 $\rightarrow$ 4.93 \\
        + Ours (adaptive) & 72.25 $\rightarrow$ 72.61 & 6.19 $\rightarrow$ 6.18 \\
        GPT-6 Astra & 89.70 $\rightarrow$ 89.42 & 6.59 $\rightarrow$ 6.54 \\
        Gemini 3.8 Flash & 87.73 $\rightarrow$ 87.37 & 6.70 $\rightarrow$ 6.65 \\
        \bottomrule
    \end{tabular}
\end{table}

\subsection{Intermediate Atomic-Answer Accuracy Inside Composed Responses}
\label{sec:intermediate-analysis}

Because RLVR rewards only the final answer, a model can reach the correct final output while failing on intermediate sub-questions. To test whether final-answer training improves visual subtask accuracy, we evaluated 7,000 saved D1--D7 responses on \ladderbenchmark{}-MINI from Qwen3-VL-8B-Thinking (Base) and + Ours (adaptive). This sample covers 100 images, seven composition levels, and five responses per level per model, corresponding to 21,000 atomic opportunities per model. We prompted GPT-5.4-mini to extract stated intermediate atomic answers blindly, without access to the images, ground-truth labels, final correctness, or model identities, requiring verbatim quotes from each response. We then scored the extracted answers against the saved atomic labels.

Table~\ref{tab:intermediate-atomic} reports the results. Across 18,609 matched atomic answers extracted for both models, atomic accuracy increases by 10.0 percentage points, from 78.6\% to 88.6\% (paired image-cluster bootstrap 95\% CI: 8.1 to 11.9 points over 10,000 resamples). Among correct final responses, the fraction with at least one observed atomic error drops from 42.5\% (685/1,611) for Base to 28.1\% (687/2,443) after adaptive training (difference: $-14.4$ points; 95\% CI: $-20.5$ to $-8.7$). Because models do not state every intermediate answer explicitly, these error rates are lower bounds. Final-answer training thus improves intermediate atomic accuracy, although correct final answers can still conceal atomic mistakes.

\begin{table}[!htbp]
    \centering
    \caption{\textbf{Intermediate atomic-answer analysis across 7,000 saved D1--D7 responses on \ladderbenchmark{}-MINI.} Stated atomic answers were extracted blindly by GPT-5.4-mini with supporting quotes and scored against saved atomic labels. Confidence intervals are computed using 10,000 paired image-cluster bootstrap resamples. Mistake rates among correct final responses are lower bounds because some intermediate values are not explicitly stated.}
    \label{tab:intermediate-atomic}
    \footnotesize
    \setlength{\tabcolsep}{6pt}
    \begin{tabularx}{\linewidth}{@{}Xcc@{}}
        \toprule
        Metric & Base & + Ours (adaptive) \\
        \midrule
        Atomic answers extracted (\%) & 92.4 & 95.6 \\
        Atomic accuracy on 18,609 matched extracted answers (\%) & 78.6 & \textbf{88.6} \\
        Correct final responses with at least one observed atomic error (\%, lower bound) & 42.5 & \textbf{28.1} \\
        \bottomrule
    \end{tabularx}
\end{table}

\subsection{Per-Level Accuracy, Paired Ladder Confidence Intervals, and Response Completion}
\label{sec:per-level-bootstrap}

Because pass@5 proficiency stops at the first failed level, we also report accuracy separately at each difficulty level on \ladderbenchmark{}-MINI (Table~\ref{tab:per-level-mini}). Adaptive training improves accuracy across all levels from D0 to D7. On atomic questions (D0), accuracy increases from 77.4\% for Base to 89.4\% with adaptive training, while D0-only training with the same number of optimizer steps reaches 79.2\%. Gains persist through D7, rising from 38.0\% to 61.2\%.

To account for dependence across levels and samples from the same image, we compute paired whole-image-ladder bootstrap confidence intervals across the 100 \ladderbenchmark{}-MINI images (10,000 resamples, preserving all eight levels and five responses per level). On MINI, adaptive training increases overall accuracy over Base by 22.30 percentage points (49.95\% to 72.25\%, Table~\ref{tab:in-task-mini}; 95\% CI: 18.05 to 26.75) and pass@5 proficiency by 1.64 levels (4.55 to 6.19; 95\% CI: 1.02 to 2.28). Missing final answers also decrease from 23.73\% for Base to 3.55\% with adaptive training.

\begin{table}[!htbp]
    \centering
    \caption{\textbf{Per-level accuracy (\%) on \ladderbenchmark{}-MINI.} Mean accuracy across five responses per question for Qwen3-VL-8B-Thinking (Base) and + Ours (adaptive) at each difficulty level D0--D7. Adaptive training improves accuracy at every level.}
    \label{tab:per-level-mini}
    \footnotesize
    \setlength{\tabcolsep}{6pt}
    \begin{tabular}{@{}lcccccccc@{}}
        \toprule
        Model & D0 & D1 & D2 & D3 & D4 & D5 & D6 & D7 \\
        \midrule
        Qwen3-VL-8B-Thinking (Base) & 77.4 & 62.6 & 51.0 & 46.4 & 43.4 & 41.2 & 39.6 & 38.0 \\
        + Ours (adaptive) & \textbf{89.4} & \textbf{79.0} & \textbf{72.2} & \textbf{70.0} & \textbf{73.2} & \textbf{69.2} & \textbf{63.8} & \textbf{61.2} \\
        \bottomrule
    \end{tabular}
\end{table}

\subsection{Output-Token Budget Sensitivity}
\label{sec:output-budget-sweep}

Baseline responses sometimes reach the 8,192-token generation limit before producing a final answer (Figure~\ref{fig:output-examples}). To test whether truncation accounts for the performance gap, we re-evaluate Qwen3-VL-8B-Thinking (Base) on \ladderbenchmark{}-MINI with output limits of 16K, 32K, and 64K tokens while keeping prompts, sampling parameters, and scoring fixed.

Table~\ref{tab:output-budget-sweep} shows that doubling the budget from 8K to 16K raises Base accuracy on MINI from 49.95\% to 59.15\% and pass@5 proficiency from 4.55 to 5.27. Increasing the limit to 32K and 64K adds less than one percentage point of accuracy (59.50\% and 59.90\%) and yields no further proficiency gains (4.95 and 5.22). Even with eight times the token budget, Base remains well below adaptive training evaluated at 8K tokens on MINI (72.25\% accuracy, 6.19 proficiency; Table~\ref{tab:in-task-mini}). Truncation and missing final answers therefore do not explain the observed gains.

\begin{table}[!htbp]
    \centering
    \caption{\textbf{Output-token budget sweep on \ladderbenchmark{}-MINI.} Raising the generation limit for Qwen3-VL-8B-Thinking (Base) up to 64K tokens plateaus below 60\% accuracy, remaining well below adaptive training evaluated at 8K tokens.}
    \label{tab:output-budget-sweep}
    \footnotesize
    \setlength{\tabcolsep}{6pt}
    \begin{tabular}{@{}lccc@{}}
        \toprule
        Model & Output limit & Accuracy (\%) & Pass@5 proficiency \\
        \midrule
        Qwen3-VL-8B-Thinking (Base) & 8K & 49.95 & 4.55 \\
        Qwen3-VL-8B-Thinking (Base) & 16K & 59.15 & 5.27 \\
        Qwen3-VL-8B-Thinking (Base) & 32K & 59.50 & 4.95 \\
        Qwen3-VL-8B-Thinking (Base) & 64K & 59.90 & 5.22 \\
        \midrule
        + Ours (adaptive) & 8K & \textbf{72.25} & \textbf{6.19} \\
        \bottomrule
    \end{tabular}
\end{table}

\subsection{Program-Family Breakdown: Lightweight Aggregation vs.\ General Symbolic Programs}
\label{sec:program-split}

To test whether the gains stem primarily from simple aggregation over bundled answers (sum, min, or max), we partition the saved D1--D7 responses on \ladderbenchmark{}-MINI by program type without additional inference. Only 12 of the 100 ladders use sum, min, or max. The remaining 88 use general symbolic programs, such as affine expressions, sorting, recurrences, graph queries, and combinatorial optimization.

Table~\ref{tab:program-split} reports accuracy for both groups. On the 88 general symbolic ladders, adaptive training improves over Base by 24.2 percentage points (from 42.8\% to 67.0\%; 95\% CI: 19.3 to 29.3), compared to 47.9\% for text-only RLVR and 46.4\% for D0-only. On the 12 aggregation ladders, adaptive training improves over Base by 20.7 percentage points (from 69.5\% to 90.2\%; 95\% CI: 6.4 to 37.1). These gains indicate that the improvements extend beyond simple answer bundling and reflect both visual grounding and symbolic composition.

\begin{table}[!htbp]
    \centering
    \caption{\textbf{Program-family accuracy breakdown (\%) on \ladderbenchmark{}-MINI (D1--D7).} Saved responses are split between simple aggregation programs (sum, min, max; 12 ladders) and all other symbolic programs (88 ladders). Parentheses in the rightmost column report 95\% confidence intervals for Ours minus Base.}
    \label{tab:program-split}
    \footnotesize
    \setlength{\tabcolsep}{4pt}
    \resizebox{\linewidth}{!}{%
    \begin{tabular}{@{}lcccccc@{}}
        \toprule
        Program group & Ladders & Base & + Text-only & + D0-only & + Ours (adaptive) & Ours $-$ Base (95\% CI) \\
        \midrule
        Sum, min, max (lightweight aggregation) & 12 & 69.5 & 74.8 & 76.0 & \textbf{90.2} & +20.7 (6.4 to 37.1) \\
        All other symbolic programs & 88 & 42.8 & 47.9 & 46.4 & \textbf{67.0} & +24.2 (19.3 to 29.3) \\
        \bottomrule
    \end{tabular}%
    }
\end{table}

\end{document}